\pdfoutput=1
\documentclass[10pt,twocolumn,letterpaper]{article}
\PassOptionsToPackage{table}{xcolor}
\usepackage[pagenumbers]{cvpr}

\usepackage[table]{xcolor}
\usepackage{multirow}
\usepackage{tabularx}
\usepackage{array}
\usepackage{adjustbox}
\usepackage{amsmath,amssymb}

\newcommand{\best}[1]{\cellcolor{red!25}\textbf{#1}}
\newcommand{\second}[1]{\cellcolor{yellow!35}{#1}}

\definecolor{cvprblue}{rgb}{0.21,0.49,0.74}

\makeatletter
\newcommand{\supplabel}[2]{\expandafter\gdef\csname r@#1\endcsname{{#2}{}{}{}{}}}
\makeatother
\supplabel{sec:supp:training}{6}
\supplabel{sec:supp:stages}{6.1}
\supplabel{sec:supp:editing}{7}
\supplabel{sec:supp:edit_procedure}{7.1}
\supplabel{sec:supp:edit_quadform}{7.3}
\supplabel{sec:supp:eval}{8}
\supplabel{sec:supp:bouncingballs}{9.1}
\supplabel{sec:supp:neu3d}{9.2}
\supplabel{sec:supp:hypernerf_qual}{9.3}
\supplabel{sec:supp:efficiency}{10}
\supplabel{sec:supp:warp}{11.1}
\supplabel{sec:supp:spline}{11.2}
\supplabel{tab:supp_editing}{6}
\usepackage[pagebackref,breaklinks,colorlinks,allcolors=cvprblue]{hyperref}
\makeatletter\@namedef{ver@eso-pic.sty}{2023/05/03}\makeatother 
\usepackage{pdfpages}

\newcommand{\modelname}{DAMN-GS}

\title{\modelname{}: Decoupled Appearance and Motion \\for Non-rigid Gaussian Splatting}

\author{
Mahtab Dahaghin$^{1,2,3}$ \quad David Svitov$^{1,2}$ \quad Alessio Del Bue$^{2}$ \quad
Vittorio Murino$^{2,1}$ \quad Bodo Rosenhahn$^{3}$\\[4pt]
$^1$University of Genoa, Italy \quad
$^2$Istituto Italiano di Tecnologia, Genoa, Italy\\
$^3$Leibniz Universit\"at Hannover, Germany
}

\begin{document}

\twocolumn[{
\maketitle
\begin{center}
\captionsetup{type=figure}
    \includegraphics[width=\linewidth]{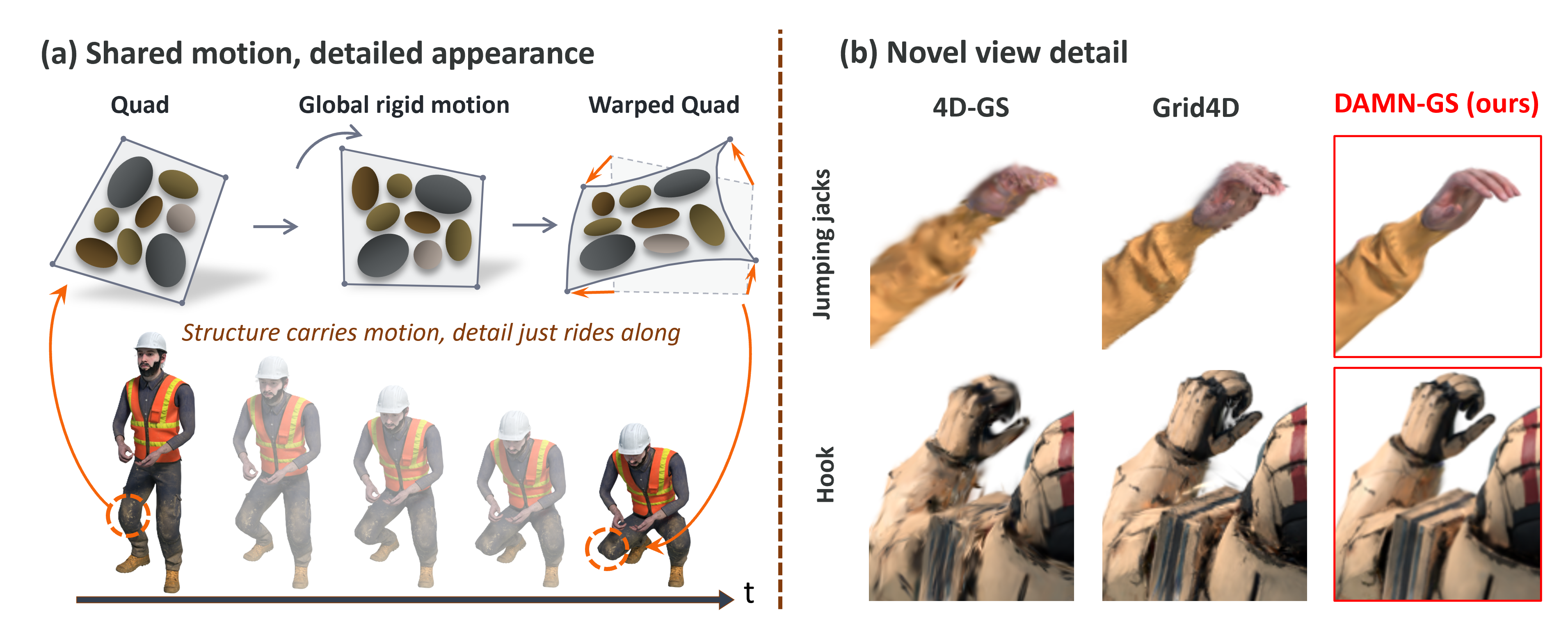}
    \caption{\textbf{Structure carries motion, detail just rides along.}
We introduce Quads, hierarchical scene primitives comprising a deformable rectangular parent and nested Gaussians. (a) Each parent receives one deformation-field query for its global rigid motion, while four corner controls define a spatially varying local warp. Nested Gaussians follow this warp analytically, without individual deformation-field queries. (b) Novel-view comparisons on Jumping Jacks and Hook show that DAMN-GS preserves finer details than 4D-GS~\cite{wu2024fourdimensional} and Grid4D~\cite{xu2024grid4d}.\label{fig:teaser}}
\end{center}
}]

\begin{abstract}

Dynamic Gaussian splatting captures fine appearance detail with dense Gaussians, but querying a deformation field for each Gaussian per frame makes motion computation scale with appearance density. Organizing motion around scene structure allows many detail primitives to share a compact deformation model. We introduce \modelname{}, a dynamic scene representation built from Quads, each comprising a deformable rectangular parent and nested Gaussians. We first reconstruct coarse geometry with the parents, then initialize Gaussians in their local frames. Each parent receives one deformation-field query per frame for rigid motion, while four learned corner controls define a spatially varying local warp that the Gaussians follow analytically.
The same warp mechanism makes a trained scene editable without retraining. When a part is re-posed, the surrounding Quads follow, and each Quad absorbs residual non-rigid motion by warping its corners, allowing surfaces to stretch and bend, with fewer artifacts on average than prior editable methods.
\modelname{} outperforms state-of-the-art methods in average PSNR on D-NeRF with $13.5\times$ fewer deformation queries than Grid4D, and at a matched number of Gaussians renders faster on every scene and is more accurate on average. For compact deployment, fitted cubic B-splines can replace the deformation field after training. The fitted global trajectories occupy $2.5\times$ less storage than the deformation field they replace, with an average PSNR decrease of 0.36 dB on D-NeRF. Project page: \url{https://mahtaabdn.github.io/damn-gs-page/}.

\end{abstract}

\section{Introduction}
\label{sec:intro}
Dynamic scene reconstruction enables rendering from new viewpoints and at different timestamps. 3D Gaussian splatting (3DGS)~\cite{kerbl20233d} combines explicit primitives with efficient rasterization for high-quality, real-time novel-view synthesis. Several dynamic extensions introduce a deformation field that predicts changes in each Gaussian’s position, orientation, and scale from its canonical location and a timestamp~\cite{yang2024deformable,wu2024fourdimensional,xu2024grid4d}. Every Gaussian added to improve appearance introduces another deformation query per frame. Appearance can require a much denser representation than motion. Neighboring Gaussians often capture different texture and geometry while moving similarly, yet querying them separately repeats motion computation across the same region. In our measurements of Grid4D~\cite{xu2024grid4d}, deformation-field evaluation accounts for approximately 58\% of frame rendering time on D-NeRF~\cite{pumarola2020dnerf}. This motivates organizing motion around scene structure so that many detail primitives can share a compact deformation model.

Shared motion representations reduce deformation queries through sparse controls, anchors, or common motion bases~\cite{scgs,adcgs,waczynska2024d,kratimenos2024dynmf}. The remaining design question is how these shared variables describe local deformation. When a detail primitive blends a few nearby
controls, the deformation it can follow depends on where the controls are
placed and how their influences overlap. We instead let motion be carried by
pieces of the surface itself. \modelname{} represents dynamic regions with
\emph{Quads}, each consisting of a deformable rectangular parent and the
Gaussians nested in it. The parents are reconstructed first: carrying learned
color and opacity textures as in BBSplat~\cite{bbsplat}, they capture coarse
geometry and global motion with few primitives, and their textures then
initialize the nested Gaussians on local grids. To move, each parent needs
only one deformation-field query per frame, which gives its rigid motion,
while four learned corner trajectories warp it bilinearly, so that a parent
can stretch, shear and bend. Because the nested Gaussians are defined in
their parent's local coordinates, they follow this warp analytically, and
their relative positions change with the surface they lie on. Appearance capacity can thus grow with the number of nested
Gaussians, without adding a single deformation-field query or any
per-Gaussian temporal coefficient. The parents serve only as motion guides:
the image is rendered from the nested Gaussians, plus plain 3DGS Gaussians for the static background.

A further benefit of this structure is that a trained scene becomes editable.
Methods that deform every Gaussian with a neural field offer no handle on
motion. Control-point methods such as SC-GS~\cite{scgs} expose sparse nodes, but each Gaussian blends several of them, so an edit smears appearance where node influences change, and triangle-based D-MiSo~\cite{waczynska2024d} moves the selected triangles rigidly, which leaves seams where they meet the rest of the scene. Quads provide natural handles: they are surface patches, and each carries its own warp. To re-pose a part, we move its Quads; the surrounding Quads follow as rigidly as possible~\cite{sorkine2007arap}, and each Quad takes up residual non-rigid motion by warping its corners, so the surface stretches and bends instead of tearing.

To reduce the final model size, we replace the trained deformation field with explicit parent trajectories. We sample the global parent transformations and fit cubic B-splines by linear least squares. Together with the explicitly parameterized corner trajectories, these splines define the motion of each Quad, allowing the deformation field to be discarded. At inference, spline evaluation provides global parent motion, while corner evaluation defines the local warp used to transport Gaussian children analytically before rasterization. The resulting representation supports network-free playback and interpolation within the observed interval.

On D-NeRF, at a matched Gaussian count, DAMN-GS renders faster than Grid4D~\cite{xu2024grid4d}, which uses the same field, on every scene and is more accurate on average. Across the evaluated budgets, increasing the Gaussian count improves DAMN-GS, while Grid4D shows no corresponding gain.
To summarise, our contributions are as follows:

\begin{itemize}

\item We introduce Quads, a primitive type that combines a deformable rectangular parent with nested Gaussians. Each parent receives its rigid motion from one deformation-field query per frame and bends through its corners, so added Gaussians add detail but no motion cost.
\item Our Quad design makes trained scenes editable by construction: the
same corner warp that models motion also absorbs the non-rigid part of an
edit, allowing local deformation around the edited joint, with fewer artifacts on average than prior editable dynamic Gaussian methods.

\item We propose a post-training conversion that replaces the deformation
field with fitted cubic B-splines, enabling network-free rendering with reduced motion storage.

\end{itemize}

\section{Related Work}
\label{sec:related}
\subsection{Dynamic Scene Representations}
Early dynamic radiance fields represent a scene in a canonical space and
learn its deformation over time. D-NeRF and Nerfies map each observation into
this canonical space with a learned deformation~\cite{pumarola2020dnerf,park2021nerfies},
and HyperNeRF adds ambient dimensions so that topological changes can also be
represented~\cite{park2021hypernerf}. Later work replaces the large MLPs with
explicit spatio-temporal features for faster training: TiNeuVox uses
time-aware voxel features, while K-Planes and HexPlane factorize the 4D
volume into planes~\cite{fang2022fast,fridovichkeil2023kplanes,cao2023hexplane}.

3D Gaussian splatting~\cite{kerbl20233d} brought explicit primitives and fast
rasterization to static scenes, and dynamic variants largely keep the
canonical-plus-deformation design. Deformable-3DGS queries a deformation MLP
at every Gaussian~\cite{yang2024deformable}; Wu et al.'s 4D-GS and Grid4D
encode the same per-Gaussian deformation with plane-based and hash-based
features, respectively~\cite{wu2024fourdimensional,xu2024grid4d}. Yang et al.'s
4DGS instead optimizes spacetime Gaussians directly~\cite{yang4dgs}. In both
families, motion is attached to individual Gaussians, either through one field
query per Gaussian per frame or through temporal parameters stored per Gaussian.

\subsection{Shared Motion Representations}
Several methods let many Gaussians share fewer motion carriers.
SC-GS blends transformations predicted at sparse control points using learned influence radii~\cite{scgs}, and HAIF-GS
refines motion anchors hierarchically with flow guidance~\cite{chen2025haifgs}. Anchor-based methods instead
generate Gaussians from the carrier: Scaffold-GS decodes local Gaussians from
anchors~\cite{scaffoldgs}, ADC-GS shares an anchor's position update among its
children while networks refine time-dependent appearance~\cite{adcgs}, and
4D-Scaffold-GS decodes per-Gaussian velocities and temporal opacity from anchor
features~\cite{4dscaffold}. In hierarchies, D-MiSo lets subordinate Gaussians
inherit the rigid motion of a core Gaussian, with predicted rotation updates~\cite{waczynska2024d}, while DynMF combines shared motion bases with per-Gaussian coefficients~\cite{kratimenos2024dynmf}. Quads also share motion, but the carrier is a piece of surface rather
than a point: each Gaussian belongs to one Quad and follows its bilinear
warp in closed form, without blending weights, per-Gaussian decoders, or
temporal parameters.

\subsection{Surface Attachment and Textured Primitives}

Another line of work ties Gaussians to surfaces. SuGaR regularizes Gaussians
toward surfaces and refines them while bound to an extracted mesh~\cite{sugar},
and GaMeS parameterizes Gaussians on mesh faces, also supporting disconnected
triangle soups without an input mesh~\cite{games}. Other methods make the
primitives themselves planar: 2DGS uses flat Gaussian discs~\cite{2dgs}, and
BBSplat textured planar billboards~\cite{bbsplat}. Our parents start as such
billboards, reconstructed with the formulation of BBSplat, and then hand their
appearance over to the nested Gaussians. From then on they serve
as deformation guides rather than rendered primitives, and no global mesh connectivity is required.

\subsection{Explicit Trajectories and Field Replacement}
Explicit motion models store a trajectory for every Gaussian, learned during
reconstruction: polynomial and Fourier residuals in
Gaussian-Flow~\cite{lin2024gaussian}, parametric trajectories in Spacetime Gaussian
Feature Splatting~\cite{stg}, interpolated keyframes in Ex4DGS~\cite{lee2024fully},
and motion-adaptive cubic Hermite splines in SplineGS~\cite{park2025splinegs}.
PlenOctrees, MobileNeRF and BakedSDF instead convert trained neural
representations into efficient explicit structures~\cite{plenoctrees,mobilenerf,bakedsdf}.
We bring this conversion to motion: since all motion lives in the parents, a
trained deformation field can be replaced by compact splines for the Quads
alone, rather than for every Gaussian.

\begin{figure*}[t]
    \centering
    \includegraphics[width=\textwidth]{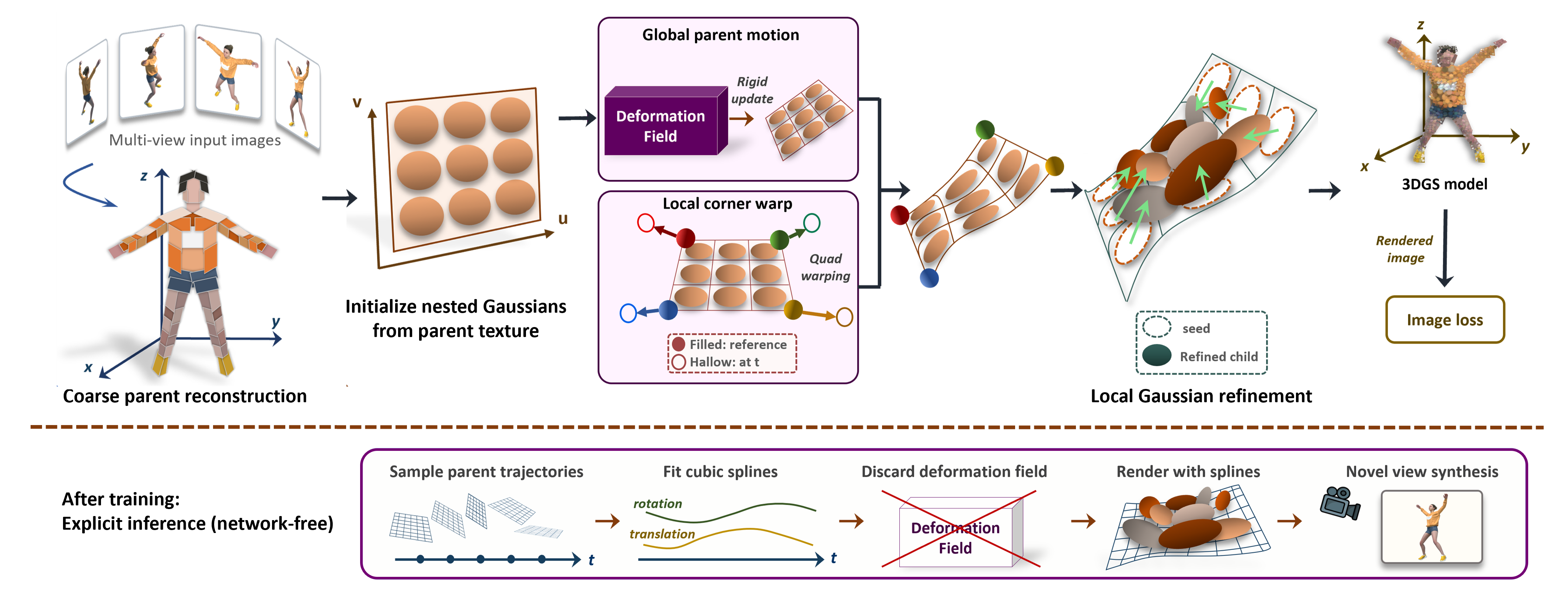}
    \caption{\textbf{\modelname{} pipeline.}
We reconstruct coarse geometry with rectangular parents,
then nested Gaussians are initialized on local grids
to form Quads. Each Quad receives one deformation-field query for global
pose, while four corner controls define a spatially varying warp. The Gaussians' local geometry and appearance are jointly refined
with motion through rendering losses.
After training, fitted cubic B-splines replace the global deformation field,
enabling network-free inference while retaining the corner warp and
Gaussian transport.}
    \label{fig:pipeline}
\end{figure*}

\section{Method}
\label{sec:method}

In most dynamic scenes, appearance varies on a much finer scale than motion.
On a printed shirt, the texture is detailed everywhere, but the
cloth folds as one surface, so neighboring Gaussians differ in color while
moving almost identically. Per-Gaussian deformation repeats the same motion
computation for each of them, one field query per Gaussian per frame. We instead attach motion
to small surface patches and let the Gaussians on each patch share it.

We call these patches \emph{Quads}. A Quad couples a \emph{parent}, a rectangle in 3D whose four corners can be
displaced, which deforms it into a bilinear patch, with the 3D Gaussians
nested in it, its \emph{children}. The parent carries the motion, the children carry the
appearance. A rigid patch cannot follow a bending surface, so a
parent moves in two ways: rigidly, through one deformation-field query per
frame, and locally, through corner controls that let the
rectangle stretch, shear and bend. The children live in their parent's local
coordinates and follow both motions in closed form. Children of one Quad can
thus move relative to each other, yet a scene with $P$ Quads and $N\gg P$
children needs only $P$ field queries per frame.

Training happens in two stages (Fig.~\ref{fig:pipeline}; losses in Supp.~\ref*{sec:supp:stages}). First, the parents
are optimized on their own as textured billboards~\cite{bbsplat}, which
capture coarse geometry, appearance and motion with comparatively few
primitives. Each parent is then filled with children initialized from its
textures. From then on, only the children are rendered and everything
is optimized jointly. In scenes with a static background, we represent the
background with plain 3D Gaussians that never query the field, so Quads are
used only where the scene moves (Supp.~\ref*{sec:supp:training}).

\subsection{Quad Primitives}
\label{sec:quads}

\paragraph{Parents.}
Parent $p$ has a canonical center $\boldsymbol\mu_p\in\mathbb R^3$, a unit
quaternion $\mathbf q_p$ with rotation $\mathbf R_p$, and positive half
extents $\mathbf s_p=(s_{p,1},s_{p,2})$. The first two axes of its local
frame span its rectangular footprint, and the third is its normal.
Following BBSplat~\cite{bbsplat}, a parent is a textured billboard: besides
a view-dependent base color in spherical harmonics, it carries learnable RGB
and opacity textures over its footprint, sampled where a camera ray meets
the rectangle. A single parent can thus represent a whole surface patch with
varying color and holes, so few parents capture the coarse geometry.

\paragraph{Children.}
Children are 3D Gaussians~\cite{kerbl20233d}. Child $j$ belongs to parent
$p=\pi(j)$ and stores local coordinates
$\boldsymbol\xi_j=(u_j,v_j,w_j)^\top$ in the frame of that parent, in world units, a unit
local quaternion $\hat{\mathbf q}_j$, positive scales
$\mathbf s_j\in\mathbb R^3$, an opacity $o_j$ and spherical-harmonic color
coefficients. These parameters are time-independent: a child's world-space
center and orientation at time $t$ come from its parent's motion.

\paragraph{Rendering.}
Parents and children are rendered by depth-ordered alpha compositing. For the
primitives covering a pixel, sorted front to back,
\begin{equation}
\mathbf C=\sum_{i}\mathbf c_i\,\alpha_i\prod_{l<i}(1-\alpha_l).
\label{eq:3dgs}
\end{equation}
For a child, $\alpha_i$ is its opacity weighted by its projected 2D Gaussian
at the pixel and $\mathbf c_i$ its view-dependent color, as in
3DGS~\cite{kerbl20233d}. For a parent, $\mathbf c_i$ is its base color plus
its RGB texture and $\alpha_i$ its opacity texture, both sampled at the
ray--rectangle intersection. Only the parents are rendered in the first stage
and only the children in the second; from then on the parents serve purely
as motion guides.

\subsection{Quad Deformation}
\label{sec:representation}

\begin{figure}[t]
\centering
\includegraphics[width=\linewidth]{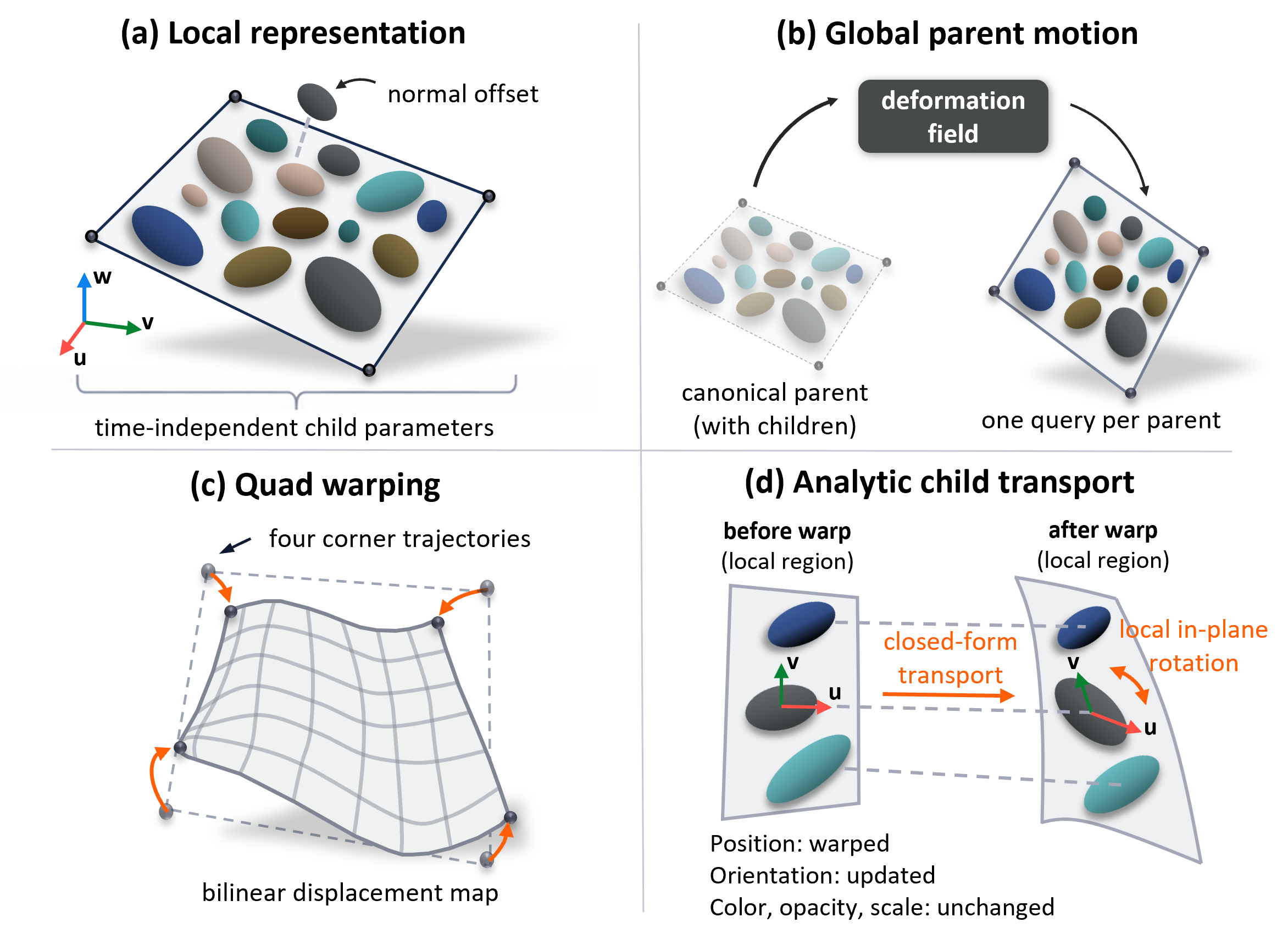}
\caption{\textbf{Quad deformation.}
Each parent receives one rigid update from the deformation field. Four corner
controls warp the Quad, and its children follow analytically through their
center and an approximate local rotation.}
\label{fig:quad_transport}
\end{figure}

A Quad deforms in three steps (Fig.~\ref{fig:quad_transport}): its parent
moves rigidly with one field query, its corner controls warp the rectangle,
and its children follow both motions.

\paragraph{Global parent motion.}

A parent's rigid motion comes from the hash-grid deformation field
$F(\mathbf x,t)$ of Grid4D~\cite{xu2024grid4d}, with normalized time
$t\in[0,1]$. Grid4D queries it per Gaussian; we query it once per
parent, at its canonical center. As in Grid4D, the output moves the center
as a point in world space, by a rotation and translation
$(\mathbf R^\delta_p(t),\mathbf t^\delta_p(t))$; separately, it turns the
parent's local frame by $\delta\mathbf q_p(t)$ and changes its
half extents by $\delta\mathbf s_p(t)$:

\begin{equation}
\begin{aligned}
\boldsymbol\mu'_p(t)&=\mathbf R^\delta_p(t)\,\boldsymbol\mu_p+\mathbf t^\delta_p(t),
\quad \mathbf s'_p(t)=\mathbf s_p+\delta\mathbf s_p(t),\\
\mathbf q'_p(t)&=\operatorname{normalize}
   \big(\mathbf q_p\otimes\delta\mathbf q_p(t)\big),
\end{aligned}
\label{eq:parent_pose}
\end{equation}
where $\otimes$ is quaternion multiplication and $\mathbf R'_p(t)$ is the
rotation of $\mathbf q'_p(t)$.
The changed extents are used only to render
the parents in the first stage. From then on, the corners and the warp are
defined on the canonical rectangle $\mathbf s_p$, and the corner controls
take over the change of shape.

\paragraph{Corner controls.}
To let a parent bend and stretch, we give it four corner controls. Corner
$k\in\{1,2,3,4\}$ has signs $(\sigma_k,\tau_k)\in\{-1,1\}^2$ and canonical
location $\hat{\mathbf c}_{p,k}=(\sigma_k s_{p,1},\tau_k s_{p,2},0)^\top$,
and is displaced in the parent's frame (two in-plane components and one
along the normal), in world units, by a cubic polynomial in time,
\begin{equation}
\boldsymbol\Delta_{p,k}(t)=\sum_{m=0}^{3}\mathbf a_{p,k,m}\,t^m,
\qquad \mathbf a_{p,k,m}\in\mathbb R^3 .
\label{eq:corner}
\end{equation}
The constant term $\mathbf a_{p,k,0}$ sets a fixed rest shape of the Quad,
and the other terms change the shape over time. The four controls amount to
$48$ learned scalars per parent and need no field query. They are
initialized to zero when the children are created, so each Quad starts as
its trained billboard. The world-space corners are
\begin{equation}
\mathbf c_{p,k}(t)=\boldsymbol\mu'_p(t)+\mathbf R'_p(t)
  \big(\hat{\mathbf c}_{p,k}+\boldsymbol\Delta_{p,k}(t)\big).
\label{eq:warped_corner}
\end{equation}

\paragraph{Quad warp.}
The corner displacements are interpolated bilinearly over the parent. At
local coordinates $(u,v)$ (world units),
\begin{equation}
\begin{aligned}
\bar u&=\operatorname{clip}(u/s_{p,1},-1,1),\\
\bar v&=\operatorname{clip}(v/s_{p,2},-1,1),\\
\omega_k(\bar u,\bar v)&=\tfrac14(1+\sigma_k\bar u)(1+\tau_k\bar v),\\
\boldsymbol\delta_p(u,v,t)&=\textstyle\sum_{k=1}^{4}
   \omega_k(\bar u,\bar v)\,\boldsymbol\Delta_{p,k}(t).
\end{aligned}
\label{eq:warp}
\end{equation}
Inside the footprint, the warped parent is the bilinear surface spanned by its
four world-space corners,
\begin{equation}
\begin{aligned}
\mathbf x_p(u,v,t)&=\boldsymbol\mu'_p(t)+\mathbf R'_p(t)
   \big((u,v,0)^\top+\boldsymbol\delta_p(u,v,t)\big)\\
&=\textstyle\sum_{k=1}^{4}\omega_k(\bar u,\bar v)\,\mathbf c_{p,k}(t).
\end{aligned}
\label{eq:guide_surface}
\end{equation}
Expanding the weights gives
$\boldsymbol\delta_p=\mathbf b_{0}+\mathbf b_{1}\bar u+\mathbf b_{2}\bar v
+\mathbf b_{3}\bar u\bar v$, with
$(\mathbf b_{0},\mathbf b_{1},\mathbf b_{2},\mathbf b_{3})
=\tfrac14\sum_k(1,\sigma_k,\tau_k,\sigma_k\tau_k)\,\boldsymbol\Delta_{p,k}$.
The first three terms are affine: they map the rectangle to a planar
parallelogram, translating, stretching, shearing, rotating, and tilting it.
The mixed term $\mathbf b_3\bar u\bar v$ turns it into a general
quadrilateral and, through its component along the normal, bends it out of
its plane into a saddle.

\paragraph{Child centers.}
A child is carried by the warped frame of its parent $p=\pi(j)$:
\begin{equation}
\mathbf x_j(t)=\boldsymbol\mu'_p(t)+\mathbf R'_p(t)
   \big(\boldsymbol\xi_j+\boldsymbol\delta_p(u_j,v_j,t)\big).
\label{eq:child_pos}
\end{equation}
A child with $w_j=0$ inside the footprint lies on the bilinear surface of
Eq.~\eqref{eq:guide_surface}; a nonzero $w_j$ offsets it along
$\mathbf R'_p(t)\mathbf e_3$, the normal of the rigidly moved frame. Since the
warp differs from point to point, children of the same parent move relative
to each other, and their relative positions follow the stretching and bending
of the surface they lie on.

\paragraph{Child orientation.}
The warp also turns the surface locally. We estimate this in-plane rotation
from the change of the warp since $t=0$:
\begin{equation}
\begin{aligned}
\boldsymbol\eta_p(u,v,t)&=\boldsymbol\delta_p(u,v,t)
                         -\boldsymbol\delta_p(u,v,0),\\
\mathbf A_p(u,v,t)&=\mathbf I_2+
 \Big[\tfrac{\partial\boldsymbol\eta_p}{\partial u},
       \tfrac{\partial\boldsymbol\eta_p}{\partial v}\Big]_{xy},\\
\theta_p(u,v,t)&=\operatorname{atan2}
    \big(A_{p,21}-A_{p,12},\,A_{p,11}+A_{p,22}\big),
\end{aligned}
\label{eq:local_angle}
\end{equation}
where $[\cdot]_{xy}$ keeps the in-plane components. $\theta_p$ is the angle of the rotation closest to $\mathbf A_p$; it equals
the rotation of its polar decomposition when $\det\mathbf A_p>0$ and stays
defined when the warp folds the Quad. With $\mathbf q^J_p$ the quaternion of this rotation about the
local normal, the world-space orientation of the child is
\begin{equation}
\mathbf q_j(t)=\mathbf q'_p(t)\otimes
  \mathbf q^J_p(u_j,v_j,t)\otimes\hat{\mathbf q}_j .
\label{eq:child_rot}
\end{equation}
Subtracting the warp at $t=0$ means that the constant corner offsets
$\mathbf a_{p,k,0}$, which only reshape the parent, do not rotate the
children; the learned $\hat{\mathbf q}_j$ already accounts for them.

\subsection{Motion Editing}
\label{sec:editing}

Since motion is carried by parents, a trained scene can be re-posed by
changing them alone; the children follow through the same transport as
during training. Most of an edit is rigid, such as an arm rotating about the
shoulder, but where the moved part meets the rest, the surface must stretch
and bend. A Quad represents both: its pose takes the rigid part, and its
corners warp the remaining non-rigid deformation.

\paragraph{Deformation of the parents.}
At a fixed time $t$, we construct a deformation graph with one node at the
centroid of each warped Quad, connected to its nearest neighbors. An edit
specifies a region, a pivot, and a rigid transformation. Parents within the
region, the \emph{handles}, receive the transformation exactly; parents
farther than a radius $r$ from the pivot remain fixed. The nodes of all other
parents are solved by as-rigid-as-possible deformation~\cite{sorkine2007arap}
of the graph, in the manner of embedded deformation~\cite{sumner2007embedded}.
Each corner of these parents is then moved to
$\tilde{\mathbf c}_{p,k}$ by blending the solved rigid transformations of
its six nearest nodes; the weights decrease with the distance to a node and
with the difference between its displacement and that of the parent's own
node, which limits blending across separated surfaces
(Supp.~\ref*{sec:supp:edit_procedure}).

\paragraph{From corners to Quads.}
The new corners of a parent are not a rigid copy of its rectangle.
We split them into a new pose and a residual warp. The rigid transformation
$(\mathbf R^e_p,\mathbf t^e_p)$ that best maps the trained corners to the new
ones,
\begin{equation}
(\mathbf R^e_p,\mathbf t^e_p)=\operatorname*{argmin}_{\mathbf R\in SO(3),\,\mathbf t}
 \sum_{k=1}^{4}\big\|\mathbf R\,\mathbf c_{p,k}(t)+\mathbf t
   -\tilde{\mathbf c}_{p,k}\big\|_2^2,
\label{eq:edit_fit}
\end{equation}
is found in closed form by the Kabsch algorithm, and gives the edited pose
$\tilde{\boldsymbol\mu}_p=\mathbf R^e_p\boldsymbol\mu'_p(t)+\mathbf t^e_p$
and $\tilde{\mathbf R}_p=\mathbf R^e_p\mathbf R'_p(t)$. The residual is
written into the corner displacements,
\begin{equation}
\tilde{\boldsymbol\Delta}_{p,k}=\tilde{\mathbf R}_p^{\top}
 \big(\tilde{\mathbf c}_{p,k}-\tilde{\boldsymbol\mu}_p\big)-\hat{\mathbf c}_{p,k},
\label{eq:edit_residual}
\end{equation}
so that Eq.~\eqref{eq:warped_corner} reproduces the new corners exactly. The
children follow by Eqs.~\eqref{eq:child_pos} and~\eqref{eq:child_rot}, with
the edited pose and corners. Where an edit stretches a Quad, its children are
scaled by the stretch of the warp at their local coordinates, so that
stretched regions stay covered (Supp.~\ref*{sec:supp:editing}). An edit is
solved in a few seconds on a CPU and needs no retraining.

\subsection{Explicit Trajectories}
\label{sec:optimization}

After training, the field is only ever queried at the fixed canonical centers
of the parents, so for each parent its output is a curve in $t$. We sample
this curve at $S=201$ uniform timestamps $t_s\in[0,1]$.
Let $\mathbf Y_p\in\mathbb R^{S\times D}$ stack the $D=13$ field outputs of
parent $p$ in Eq.~\eqref{eq:parent_pose}, with rotations as quaternions.
With $M$ cubic B-spline basis functions $\beta_r(t)$ on a clamped uniform
knot vector and $B_{sr}=\beta_r(t_s)$, we solve
\begin{equation}
\mathbf C_p=\operatorname*{argmin}_{\mathbf C\in\mathbb R^{M\times D}}
 \big\|\mathbf B\mathbf C-\mathbf Y_p\big\|_F^2 ,
\label{eq:spline_fit}
\end{equation}
and evaluate the motion as
\begin{equation}
\hat{\mathbf y}_p(t)=\mathbf C_p^\top\boldsymbol\beta(t),
\qquad \boldsymbol\beta(t)=\big(\beta_1(t),\ldots,\beta_M(t)\big)^\top ,
\label{eq:spline_eval}
\end{equation}
which replaces the field output in Eq.~\eqref{eq:parent_pose}.

The basis matrix $\mathbf B\in\mathbb R^{S\times M}$ is shared by all
parents, so the fit is a single pseudo-inverse for every parent,
without optimization. Evaluated quaternions are normalized when converted
to rotations, and because the field is continuous in $t$, consecutive samples
carry no sign flips. The corner coefficients and the children are kept as
trained, and the field is discarded. We use $M=32$ as a common budget.

\section{Experiments}
\label{sec:experiments}
\subsection{Experimental Setup}
\label{sec:exp:setup}
\paragraph{Datasets.}
D-NeRF~\cite{pumarola2020dnerf} contains eight synthetic scenes of a single
moving object. Following prior work~\cite{xu2024grid4d,chen2025haifgs,xue2026garo},
we evaluate seven of them at $800\times800$ on the 20 test views of each scene.
HyperNeRF~\cite{park2021hypernerf} contains real scenes captured with two cameras. Following 4D-GS~\cite{wu2024fourdimensional},
we use its four vrig scenes at half resolution. We also evaluate on the
multi-view Neu3D dataset~\cite{li2022neural}.

\paragraph{Metrics.}
On D-NeRF, we report PSNR, SSIM and LPIPS on a black background, as in
Grid4D~\cite{xu2024grid4d}; on HyperNeRF, PSNR and MS-SSIM, as in 4D-GS~\cite{wu2024fourdimensional}; on Neu3D, PSNR and SSIM (Supp.~\ref*{sec:supp:eval}).

\paragraph{Baselines.}
We compare with 4D-GS~\cite{wu2024fourdimensional},
D-MiSo~\cite{waczynska2024d},
Deformable-3DGS~\cite{yang2024deformable},
SC-GS~\cite{scgs}, and Grid4D~\cite{xu2024grid4d}.
Grid4D is the most direct comparison because we
use a similar deformation-field architecture.

\begin{table*}[t]
\centering
\caption{\textbf{Quantitative comparison on D-NeRF}
($800{\times}800$, black background.
\best{Red}\,=\,best, \second{yellow}\,=\,second best.)}
\label{tab:per_scene}
\resizebox{\textwidth}{!}{%
\begin{tabular}{lccc|ccc|ccc|ccc}
\toprule
& \multicolumn{3}{c|}{\textbf{Bouncing Balls}} & \multicolumn{3}{c|}{\textbf{Hell Warrior}} & \multicolumn{3}{c|}{\textbf{Hook}} & \multicolumn{3}{c}{\textbf{Jumping Jacks}}\\
\textbf{Method} & PSNR$\uparrow$ & SSIM$\uparrow$ & LPIPS$\downarrow$ & PSNR$\uparrow$ & SSIM$\uparrow$ & LPIPS$\downarrow$ & PSNR$\uparrow$ & SSIM$\uparrow$ & LPIPS$\downarrow$ & PSNR$\uparrow$ & SSIM$\uparrow$ & LPIPS$\downarrow$\\
\midrule

4D-GS~\cite{wu2024fourdimensional} & 37.55 & 0.991 & 0.016  & 37.71 & 0.973 & 0.041 & 34.63 & 0.977 & 0.025 & 34.15 & 0.982 & 0.021\\
DeformGS~\cite{yang2024deformable} & \second{41.60} & \best{0.996} & \second{0.009} & 41.16 & 0.986 & 0.027 & 37.12 & 0.986 & 0.016 & 37.69 & 0.990 & 0.014\\
D-MiSo~\cite{waczynska2024d}                         & 40.49 & 0.993 & 0.011 & 39.71 & 0.983  &	0.031  & 36.42 &	0.984  & 0.018  & \second{40.33} & \second{0.993} & 0.009\\
SC-GS~\cite{scgs}                & 38.24 & 0.992 & 0.012 & 41.94 & 0.988 & 0.020 & 38.85 & \second{0.990} & 0.011 & 40.01 & \second{0.993} & \second{0.008}\\

Grid4D~\cite{xu2024grid4d}                & \best{42.25} & \best{0.996} & \best{0.008} & \second{42.76} & \second{0.990} & \second{0.016} & \second{38.91} & \second{0.990} & \second{0.009} & 39.23 & 0.992 & \second{0.008}\\
\midrule
\textbf{\modelname{} (ours)}              & 41.36 & \second{0.995} & \best{0.008} & \best{42.77} & \best{0.991} & \best{0.015} & \best{40.27} & \best{0.992} & \best{0.007} & \best{40.50} & \best{0.994} & \best{0.006}\\
\bottomrule
\toprule
& \multicolumn{3}{c|}{\textbf{Mutant}} & \multicolumn{3}{c|}{\textbf{Stand Up}} & \multicolumn{3}{c|}{\textbf{T-Rex}} & \multicolumn{3}{c}{\textbf{Mean (7 scenes)}}\\
\textbf{Method} & PSNR$\uparrow$ & SSIM$\uparrow$ & LPIPS$\downarrow$ & PSNR$\uparrow$ & SSIM$\uparrow$ & LPIPS$\downarrow$ & PSNR$\uparrow$ & SSIM$\uparrow$ & LPIPS$\downarrow$ & PSNR$\uparrow$ & SSIM$\uparrow$ & LPIPS$\downarrow$\\
\midrule
4D-GS~\cite{wu2024fourdimensional} & 37.96 & 0.989 & 0.013 & 38.17 & 0.989 & 0.012 & 31.86 & 0.983 & 0.022 & 36.00 & 0.983 & 0.021\\
DeformGS~\cite{yang2024deformable} & 42.13 & 0.994 & 0.007 & 43.63 & 0.994 & 0.009 & 37.91 & 0.993 & 0.010 & 40.18 & 0.991 & 0.013\\
D-MiSo~\cite{waczynska2024d}     & 40.96 & 0.992 & 0.010 & 45.02 & \second{0.995} & 0.007 & 40.01 & \second{0.994} & \second{0.009} & 40.42 & 0.991 & 0.014\\

SC-GS~\cite{scgs}                & 43.25 & \second{0.996} & 0.005 & \second{46.59} & \best{0.997} & \second{0.004} & 40.05 & \best{0.995} & \second{0.009} & 41.28 & \second{0.993} & 0.010\\

Grid4D~\cite{xu2024grid4d}                & \second{43.99} & \second{0.996} & \second{0.004} & 46.44 & \best{0.997} & \second{0.004} & \second{40.11} & \best{0.995} & \best{0.008} & \second{41.96} & \best{0.994} & \second{0.008}\\
\midrule
\textbf{\modelname{} (ours)}              & \best{44.71} & \best{0.997} & \best{0.003} & \best{47.37} & \best{0.997} & \best{0.003} & \best{40.18} & \best{0.995} & \best{0.008} & \best{42.45} & \best{0.994} & \best{0.007}\\
\bottomrule
\end{tabular}%
}
\end{table*}

\subsection{Results on D-NeRF}
\label{sec:exp:dnerf}
Table~\ref{tab:per_scene} reports results on the evaluated scenes,
with every baseline in its official configuration. \modelname{} achieves
the highest average PSNR among the compared methods.
Since added Gaussians cost no field queries, our models can afford more of
them than Grid4D, which improves quality; densifying Grid4D
instead lowers its PSNR, and our advantage also holds at matched counts
(Sec.~\ref{sec:efficiency}). The largest gains are on the articulated
characters \textit{Hook}, \textit{Jumping Jacks} and \textit{Stand Up},
whose limbs swing and bend at the joints. We trail Grid4D only on
\textit{Bouncing Balls}, whose uniformly colored balls squash on contact
with the floor (Supp.~\ref*{sec:supp:bouncingballs}).

\begin{figure*}[t]
    \centering
    \includegraphics[width=\textwidth]{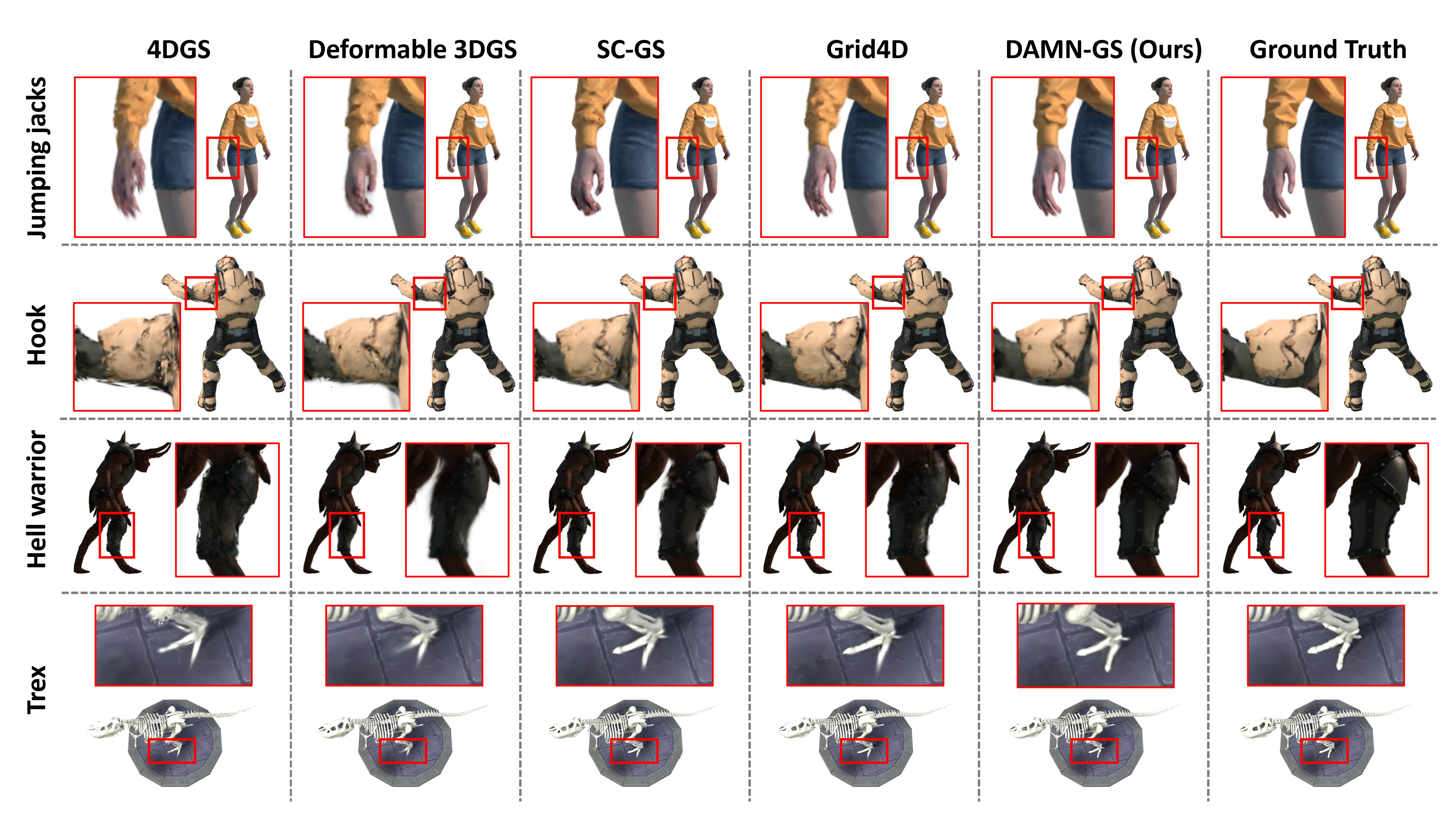}
    \caption{\textbf{Qualitative comparison on D-NeRF.}
\modelname{}, Grid4D, SC-GS, Deformable-3DGS and 4D-GS, each shown at the
same test view and timestamp, next to the ground truth.}
    \label{fig:dnerf_qualitative}
\end{figure*}

\paragraph{Qualitative results.}
Figure~\ref{fig:dnerf_qualitative} compares \modelname{} with 4D-GS,
Deformable-3DGS, SC-GS and Grid4D.
The baselines blur the fingers on \textit{Jumping Jacks} and the detail on
the moving arm in \textit{Hook}, lose the edges of the armor plates in
\textit{Hell Warrior}, and blur the claws of \textit{T-Rex} or surround
them with floaters. \modelname{} keeps all of these sharp and is the closest
to the ground truth. Because the Gaussians move with their parent, fine
structures such as fingers are carried through the motion as one piece
instead of drifting apart.

\subsection{Results on Real Scenes}
\label{sec:exp:hypernerf}
On HyperNeRF, Table~\ref{tab:hypernerf} compares \modelname{} with Grid4D,
retrained from the same initial points, and with the published results of
4D-GS. \modelname{} achieves the best mean PSNR and MS-SSIM and the best
MS-SSIM on every scene, and improves PSNR over Grid4D on every scene. On
Neu3D, against the published results of both baselines, it achieves the
highest mean PSNR (Supp.~\ref*{sec:supp:neu3d}, \ref*{sec:supp:hypernerf_qual}).

\begin{table}[t]
\centering
\caption{\textbf{Real scenes.} Top: HyperNeRF~\cite{park2021hypernerf}
(vrig), PSNR and MS-SSIM. Bottom: Neu3D~\cite{li2022neural}, mean PSNR and
SSIM over six scenes (per scene in Supp.~\ref*{sec:supp:neu3d}).
$^\dagger$Published results. Bold: best.}
\label{tab:hypernerf}
\footnotesize\setlength{\tabcolsep}{3pt}
\begin{adjustbox}{max width=\linewidth}
\begin{tabular}{l|cc|cc|cc}
\toprule
& \multicolumn{2}{c|}{4D-GS$^\dagger$} & \multicolumn{2}{c|}{Grid4D} & \multicolumn{2}{c}{\textbf{Ours}}\\
Scene & PSNR$\uparrow$ & MS-SSIM$\uparrow$ & PSNR$\uparrow$ & MS-SSIM$\uparrow$ & PSNR$\uparrow$ & MS-SSIM$\uparrow$\\
\midrule
3D Printer  & 22.1 & 0.81 & 22.35 & 0.823 & \textbf{22.45} & \textbf{0.825}\\
Chicken     & 28.7 & 0.93 & 29.22 & 0.942 & \textbf{30.09} & \textbf{0.957}\\
Broom       & \textbf{22.0} & 0.70 & 21.87 & 0.701 & 21.96 & \textbf{0.711}\\
Peel Banana & 28.0 & 0.94 & 28.60 & 0.947 & \textbf{29.29} & \textbf{0.955}\\
\midrule
Mean        & 25.2 & 0.845 & 25.51 & 0.853 & \textbf{25.95} & \textbf{0.862}\\
\midrule
& PSNR$\uparrow$ & SSIM$\uparrow$ & PSNR$\uparrow$ & SSIM$\uparrow$ & PSNR$\uparrow$ & SSIM$\uparrow$\\
Neu3D mean  & 31.15 & \textbf{0.940} & 31.49$^\dagger$ & 0.936$^\dagger$ & \textbf{31.62} & \textbf{0.940}\\
\bottomrule
\end{tabular}
\end{adjustbox}
\end{table}

\subsection{Motion Editing}
\label{sec:exp_editing}

\begin{figure}[t]
\centering
\includegraphics[width=\linewidth]{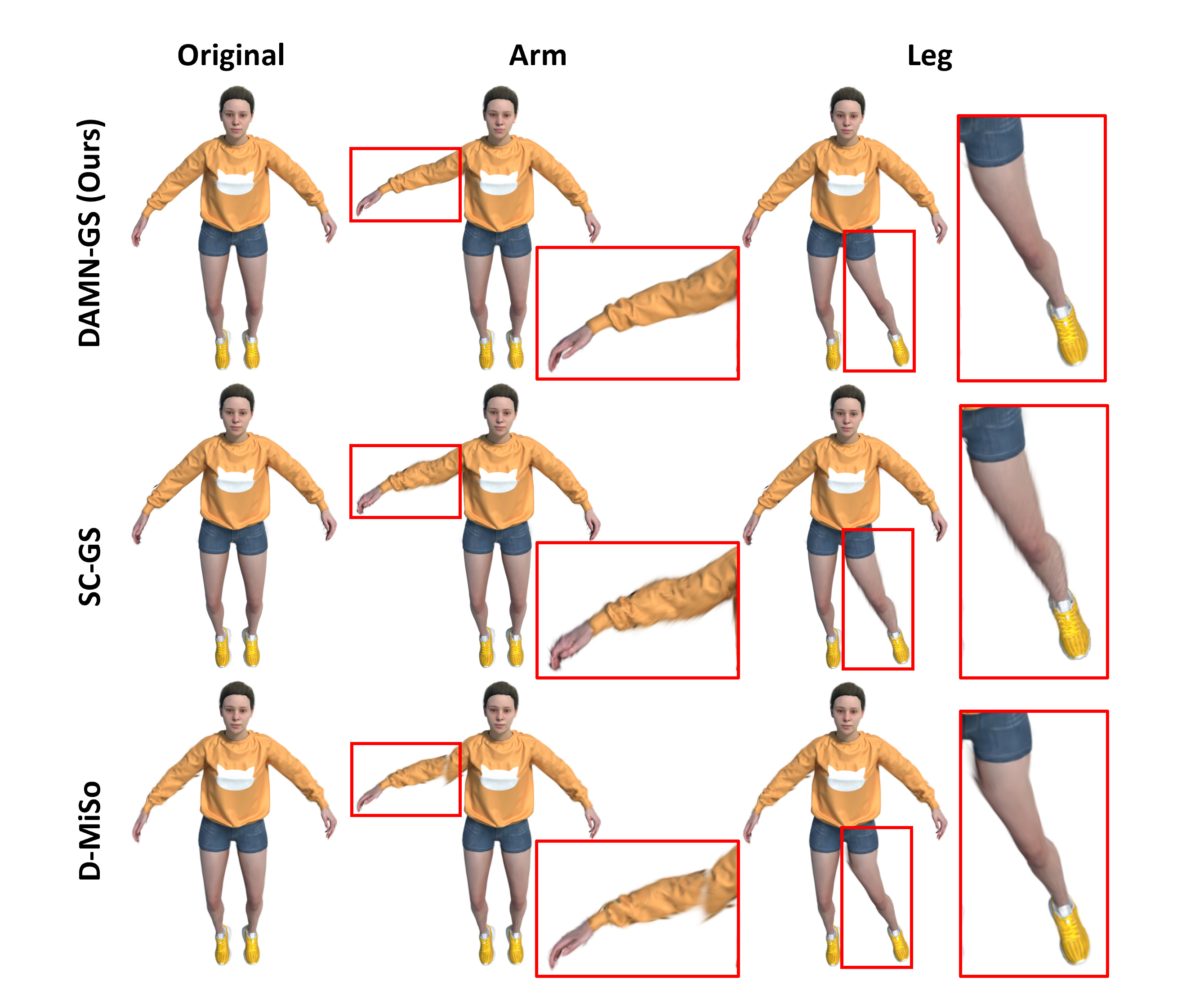}
\caption{\textbf{Motion editing.} A frozen frame of
\textit{Jumping Jacks} (left column) with the right arm rotated by
$30^\circ$ and the left leg by $20^\circ$ about the hip, edited in our model, SC-GS~\cite{scgs} and D-MiSo~\cite{waczynska2024d}.}
\label{fig:editing}
\end{figure}

We edit a frame of \textit{Jumping Jacks} (Sec.~\ref{sec:editing}),
rotating the right arm by $30^\circ$ about the shoulder and the left leg by
$20^\circ$ about the hip. SC-GS~\cite{scgs} and D-MiSo~\cite{waczynska2024d}
receive the same region, pivot and transformation, each edited with its own
procedure (Fig.~\ref{fig:editing}). In our model, the edited limbs keep their
shape and the surface stays closed where they meet the body: the sleeve and
the leg remain intact, because the Quads next to the joint absorb the bend
through their corner warps. SC-GS blends each Gaussian between sparse control
points and smears the sleeve and the thigh; D-MiSo moves the selected
triangles rigidly and opens a seam at the shoulder. Over eight edits on six scenes, ours detach the least opacity from the body
and add the fewest half-transparent pixels on average
(Supp. Table~\ref*{tab:supp_editing}).

\subsection{Efficiency and Scaling}
\label{sec:efficiency}
\modelname{} makes one field query per parent, $13.5\times$ fewer than
Grid4D on D-NeRF and $14.7\times$ on Neu3D, which makes complete frames
$1.38$--$1.45\times$ faster at matched budgets
(Supp.~\ref*{sec:supp:efficiency}). Table~\ref{tab:efficiency} compares
complete frames at matched numbers of Gaussians: at both, our models render faster on every scene and are more accurate on average, and with splines they are also
$1.6\times$ smaller at Grid4D's number, on par in PSNR. Adding Gaussians
raises our PSNR and lowers Grid4D's, so the gap grows with the budget, to
$1.03$\,dB at a larger one (Supp.~\ref*{sec:supp:efficiency}). Each Gaussian added to Grid4D is one more trajectory for its field to fit.

\begin{table}[t]
\centering
\caption{\textbf{End-to-end comparison at matched numbers of Gaussians.} Top: our children capped at Grid4D's number; bottom: Grid4D densified to ours.
Queries: field queries per frame (--: network-free). Bold: best per block.
Per-scene values in Supp.~\ref*{sec:supp:efficiency}.}
\label{tab:efficiency}
\setlength{\tabcolsep}{4pt}
\resizebox{\columnwidth}{!}{%
\begin{tabular}{l|ccccc}
\toprule
\textbf{D-NeRF mean} & Gauss. & Queries & Frame (ms)$\downarrow$ & Model (MiB)$\downarrow$ & PSNR$\uparrow$\\
\midrule
Grid4D          & 171k & 171k  & 5.82 & 90.8  & 41.96\\
Ours            & 166k & 12.6k & 4.21 & 88.4  & \textbf{42.26}\\
Ours + splines  & 166k & -- & \textbf{3.98} & \textbf{58.0} & 41.89\\
\midrule
Grid4D          & 296k & 296k  & 8.96 & 120.4 & 41.78\\
Ours            & 297k & 12.6k & 6.20 & 119.4 & \textbf{42.45}\\
Ours + splines ($M{=}32$)  & 297k & -- & \textbf{5.89} & \textbf{89.0} & 42.09\\
\bottomrule
\end{tabular}%
}
\end{table}

\subsection{Ablations}
\label{sec:ablation}
All ablations are on D-NeRF unless stated otherwise.

\paragraph{Quad warp.}
\label{sec:exp:warp}
The corner warp handles non-rigid motion inside each Quad with $48$
coefficients per parent and no field query (Supp.~\ref*{sec:supp:warp}).
Trained models rely on it: freezing its time-varying terms at evaluation
lowers PSNR by $5.69$\,dB on average. The rest of the model cannot replace
it: retraining without the warp, with the parent motion and children free
to compensate, still loses $0.47$\,dB. On the real Neu3D scenes, affine-only
Quads lose as much as removing the warp, indicating the bilinear term carries
the gain. Obtaining the corner motion from the field instead needs five
times the queries and is worse on every Neu3D scene. The same mechanism
absorbs the non-rigid part of an edit (Supp.~\ref*{sec:supp:edit_quadform}).

\paragraph{Explicit trajectories.}
\label{sec:exp:spline}
We replace the deformation field of each trained model by per-parent
splines (Sec.~\ref{sec:optimization}). With $32$ control points, the global trajectories take $2.5\times$ less storage than the field, at a mean
cost of $0.36$\,dB on the same trained models; with $16$ to $80$ control
points chosen per scene, every scene stays within $0.1$\,dB of the field at
about half its size on average (Supp.~\ref*{sec:supp:spline}).

\paragraph{Children and field.}
Table~\ref{tab:abl_components} replaces one component at a time; all
variants query the field once per parent. Training the parents alone as
textured billboards~\cite{bbsplat}, without children, costs the most and
doubles LPIPS. Flat 2D Gaussian children~\cite{2dgs} lose most on curved
surfaces seen edge-on at the silhouettes, where a surfel loses its
footprint. Replacing our deformation field (the 4D hash-grid
encoding~\cite{xu2024grid4d} with a small MLP decoder) by a single MLP of
encoded position and time~\cite{yang2024deformable} is worse on every
scene: the local grid features let neighboring parts move differently,
whereas a global MLP smooths their motion.

\begin{table}[t]
\centering
\caption{\textbf{Children and field.} Change relative to the full model on D-NeRF scenes.}
\label{tab:abl_components}
\footnotesize\setlength{\tabcolsep}{4pt}
\begin{adjustbox}{max width=\linewidth}
\begin{tabular}{@{}lrrr@{}}
\toprule
Variant & $\Delta$PSNR & $\Delta$SSIM & $\Delta$LPIPS\\
\midrule
Billboards only (no children) & $-3.51$ & $-0.0047$ & $+0.0069$\\
2D Gaussian children          & $-0.36$ & $-0.0005$ & $+0.0011$\\
Deformable 3DGS MLP field     & $-1.38$ & $-0.0014$ & $+0.0023$\\
\midrule
\textbf{\modelname{} (full)}  & --      & --        & --\\
\bottomrule
\end{tabular}
\end{adjustbox}
\end{table}

\section{Conclusion and Limitations}
\label{sec:conclusion}
\label{sec:limitations}
We presented \modelname{}, which represents a dynamic scene with Quads: deformable
rectangles that carry the motion, with nested 3D Gaussians that carry the
appearance. Because motion is paid per parent, \modelname{} is faster and, on average, more accurate than a per-Gaussian method at a matched Gaussian count, and keeps
improving as Gaussians are added. The same structure lets a trained scene be
re-posed without retraining and its field be replaced by global trajectories $2.5\times$ smaller than the field, at a cost of $0.36$\,dB.

\paragraph{Limitations.}
Quads pay off most when appearance is richer than motion. On
\textit{Bouncing Balls}, whose uniformly colored balls squash on contact,
we trail Grid4D at the moving silhouettes. A bilinear Quad cannot
curve like a cylinder or a sphere, so neighboring Quads approximate such curvature. A Quad's children share one warp, so a Quad that
covers two parts moving apart can only stretch between them, not split.
Finally, the splines cannot extrapolate beyond the recorded sequence.

{\small
\bibliographystyle{ieeenat_fullname}
\bibliography{main}
}

\clearpage


\section*{Supplementary material}

# DAMN-GS: Decoupled Appearance and Motion for Non-rigid Gaussian Splatting

Supplementary Material

This supplement gives the implementation details of DAMN-GS (Sec. 6), the details and further results of motion editing (Sec. 7), the evaluation protocol (Sec. 8), additional results on D-NeRF, Neu3D and HyperNeRF (Sec. 9), per-scene efficiency measurements (Sec. 10) and the details and per-scene results of the ablations (Sec. 11). The video on our project page (https://mahtaabdn.github.io/damn-gs-page/) shows the edits of Sec. 4.4 and Sec. 7 in motion.

## 6. Implementation Details

### 6.1. Two-stage training

**First stage: parents.** We initialize the parents from the initial point cloud of each dataset and optimize their geometry, their textures and the deformation field, rendering the parents as textured billboards (Eq. (1)). The loss is

$$\mathcal{L}^{(1)} = \mathcal{L}_{\text{image}} + \mathcal{L}_{\text{texture}} + \lambda_{\text{dist}}\,\mathcal{L}_{\text{dist}} + \lambda_{\text{r}}\,\mathcal{L}_{\text{r}}, \tag{14}$$

with $\mathcal{L}_{\text{image}}$ as in Eq. (15). $\mathcal{L}_{\text{texture}}$ are the texture regularizers of BBSplat [12], which pull the RGB textures toward zero and the opacity textures toward a Gaussian profile, with its weights. $\mathcal{L}_{\text{dist}} = \sum_{i,j} \omega_i \omega_j |z_i - z_j|$ is the depth-distortion regularizer of 2DGS [1], over the primitives $i, j$ along each ray with blending weights $\omega$ and intersection depths $z$, with $\lambda_{\text{dist}} = 10^4$ on D-NeRF and $10^3$ on Neu3D, and not used on HyperNeRF ($\lambda_{\text{dist}} = 0$); no normal-consistency term is used. $\mathcal{L}_{\text{r}} = \|G(\mathbf{x}, t) - G(\mathbf{x}+\boldsymbol{\epsilon}, t+\epsilon_t)\|_2^2$ is the smoothness regularizer of Grid4D [15], which compares the hash-grid features $G$ at a point and at a randomly perturbed copy of it in space and time, with $\lambda_{\text{r}} = 0.5$. MCMC relocation and addition [5] adjust the parent population under a fixed per-scene cap. The corner controls stay zero in this stage.

**Second stage: Quads.** Each parent then receives its children (Sec. 6.2), and the parents, the field, the corner coefficients and the children are optimized jointly. Only the children are rendered, together with the static background on Neu3D and HyperNeRF (Sec. 6.4). Children are densified and pruned as in 3DGS [4], up to a per-scene cap; a child created by cloning or splitting belongs to the parent of its source. The objective is

$$\begin{aligned}
\mathcal{L} &= \mathcal{L}_{\text{image}} + \lambda_{\text{c}}\,\mathcal{L}_{\text{corner}} + \mathcal{L}_{\text{prior}}, \\
\mathcal{L}_{\text{image}} &= (1-\lambda)\,\mathcal{L}_1 + \lambda\,\mathcal{L}_{\text{D-SSIM}}, \\
\mathcal{L}_{\text{corner}} &= \frac{1}{48P} \sum_{p=1}^{P} \sum_{k=1}^{4} \sum_{m=0}^{3} \left\|\mathbf{a}_{p,k,m}\right\|_2^2, \\
\mathcal{L}_{\text{prior}} &= \frac{\lambda_{\text{prior}}}{P} \sum_{p=1}^{P} w_p \left\|\mathbf{t}_p^{\delta}(t)\right\|_2^2,
\end{aligned} \tag{15}$$

with $\lambda = 0.2$ and $\lambda_{\text{prior}} = 0.1$. For the training view of each iteration, at its time $t$, $\mathcal{L}_1$ is the mean absolute difference between the rendered image and the ground truth over pixels and color channels, and $\mathcal{L}_{\text{D-SSIM}} = 1 - \text{SSIM}$. $\mathcal{L}_{\text{corner}}$ penalizes the corner coefficients of Eq. (3) and keeps the warp small unless the images require it. We set $\lambda_{\text{c}} = 0.1$ on D-NeRF, $0.01$ on Neu3D and $1.0$ on HyperNeRF. $\mathcal{L}_{\text{prior}}$ penalizes the translation predicted by the field for parents that are likely static: $w_p \in [0, 1]$ is a static-confidence weight, estimated from running statistics of the parent's motion for monocular sequences and from the temporal variance of the training images at the parent's projection.

**Final phase.** During the last 5k iterations of the second stage, the positions, rotations and motion of all primitives are frozen, and only the opacities and scales of the children are trained.

### 6.2. Children

**Initialization.** Each parent receives a regular grid of $3 \times 3$ children. Let $\tilde{\mathbf{s}}_p$ be the half extents of the parent, bounded below by $0.01$. Child $j$ on grid point $\mathbf{r}_j \in \{-g, 0, g\}^2$, with $g = 0.5$, starts at

$$\begin{pmatrix} u_j \\ v_j \end{pmatrix} = \tilde{\mathbf{s}}_p \odot \mathbf{r}_j, \qquad w_j = 0, \tag{16}$$

so the children cover the inner half of the parent in each direction. They start with identity local rotation and the flat scales

$$(s_{j,1}, s_{j,2}) = 0.1\,\tilde{\mathbf{s}}_p, \qquad s_{j,3} = \rho\sqrt{s_{j,1} s_{j,2}}, \tag{17}$$

with thickness ratio $\rho = 0.1$.

**Appearance transfer.** The opacity and color of each child are sampled bilinearly from the parent's textures at the

normalized coordinates $\mathbf{r}_j/g$, so the grid samples the whole texture, from edge to edge, while $g$ sets the extent of the child centers. Texture samples are aligned with the centers of the outermost texels and clamped at the border. The sampled opacity is clamped to $[0.05, 0.99]$. The sampled color is added to the parent's constant color, clamped to $[0, 1]$ and converted to the child's constant spherical-harmonic coefficient; the higher-order coefficients start at zero. The children thus start from the appearance the billboards have learned, and the billboards are no longer needed for rendering.

**Covariance and gradients.** With $\mathbf{R}_j(t)$ the rotation of $\mathbf{q}_j(t)$ (Eq. (9)), the covariance of a child is

$$\mathbf{\Sigma}_j(t) = \mathbf{R}_j(t)\, \operatorname{diag}(s_{j,1}^2, s_{j,2}^2, s_{j,3}^2)\, \mathbf{R}_j(t)^\top. \tag{18}$$

The warp acts on every child at its own local coordinates: the child moves with the warped Quad at that point (Eq. (7)) and turns with the local in-plane rotation of the warp there (Eq. (8)), while its scales keep their learned values. The children of a Quad thus deform with it as a group, and their relative positions follow its stretch, shear and bending. The ablations of Sec. 11.1 show that the warp is effective through this transport: on both datasets, it raises the mean PSNR over models retrained without it (Tables 16 and 18). When editing, the in-plane axes of the children are also scaled with the stretch of the warp (Sec. 7.1); applying this scaling during training changed the mean PSNR on D-NeRF by $-0.03$ dB, so during training the scales stay as learned. Gradients reach the field, the corner coefficients and the parent pose through the child centers and orientations (Eqs. (7) and (9)), and the child parameters directly.

**Placement.** Like the center of a Gaussian in 3DGS [4], the local coordinates $\boldsymbol{\xi}_j = (u_j, v_j, w_j)$ of a child are optimized, here in the frame of its parent, so each child settles where the images need it. Through the offset $w_j$, a child can move off the plane of the rectangle, along the normal of its parent's frame (Eq. (7)). The offset is taken along the normal of the rigidly moved frame, and the child turns with the in-plane rotation of the warp (Eq. (8)), while the out-of-plane orientation of each Quad comes from the field, through $\delta\mathbf{q}_p$ (Eq. (2)). Where a Quad bends, a child at offset $w_j$ then differs from a placement along the bent normal by about $|w_j|$ times the local tilt of the surface, a small amount for children close to their Quad. Through $(u_j, v_j)$, a child can reach past the edge of the rectangle. There, the warp is evaluated at the clipped coordinates of Eq. (5): a child beyond an edge moves with the nearest edge point, a child beyond a corner moves with that corner, and the warp is never extrapolated.

## 6.3. Corner controls

The corner coefficients are initialized to zero when the children are created. Their learning rate is held at zero for the first 2k iterations of the second stage, and the Adam moments are cleared when it is released, so that the children first settle on the trained billboards.

## 6.4. Static background

In real captures, much of every image is a static background. Quads are not needed there, so on Neu3D and HyperNeRF we represent it with plain 3D Gaussians.

**Selection.** Before the first stage, we split the initial point cloud into static and moving points.

*Fixed cameras (Neu3D).* For every training view, we compute the temporal standard deviation of its frames at each pixel and normalize it to a score in $[0, 1]$, from $0$ for no variation to $1$ for clearly moving content. An initial point is projected into every view in whose image it falls, and its score is the median over these views. Points with a score below $0.05$, i.e. points that look static in at least half of the views, form the static background. Taking the median rather than the mean or the maximum keeps points that a moving person hides in some of the views.

*Moving camera (HyperNeRF).* A static point does not stay on the same pixel, so we project each initial point into every training frame with that frame's camera and treat it as static when the colors it lands on vary little across frames. The variation is measured with a robust spread, so frames in which a moving object hides the point do not count. In both cases, the parents are initialized from the remaining points.

**Representation and training.** At the start of the second stage, each static point becomes a 3D Gaussian [4], initialized as in 3DGS from the point's position, its color and its nearest-neighbor distance. These Gaussians have no parent and never query the deformation field; they are rasterized together with the children in a single pass (Eq. (1)) and trained together with the Quads, with the same image loss. They are densified as in 3DGS, and at every densification step, static Gaussians that project onto moving pixels are removed, so that the static background does not grow into the moving regions. Table 5 gives the composition of the final Neu3D models.

**Quads alone.** Table 5 also trains every scene with Quads only. On the four scenes without a window, Quads alone reach $33.39$ dB on average, against $33.25$ dB with the static background and $32.88$ dB for the published results of Grid4D. *Coffee Martini* and *Flame Salmon* face a window, whose distant outdoor view has almost no initial points to anchor parents; there, the static Gaussians represent this

view, and Quads alone are lower by about 1.6 dB. We use the static background on all six scenes, as one configuration.

Table 5. **Composition of the final Neu3D models**: parents (field queries per frame), static background Gaussians and PSNR, and the PSNR when every scene is trained with Quads only. ✓: the scene faces a window.

| Scene | Window | Parents | Static Gauss. | PSNR | Quads only |
|---|---|---|---|---|---|
| Coffee Martini | ✓ | 9.8k | 166k | 27.78 | 26.17 |
| Cook Spinach | | 12.5k | 61k | 32.74 | 32.74 |
| Cut Beef | | 10.8k | 55k | 33.08 | 33.20 |
| Flame Salmon | ✓ | 9.8k | 203k | 28.92 | 27.27 |
| Flame Steak | | 12.3k | 52k | 33.49 | 33.58 |
| Sear Steak | | 13.3k | 65k | 33.68 | 34.03 |
| Mean | | 11.4k | 100k | 31.62 | 31.17 |

# 7. Motion Editing

## 7.1. Procedure

An edit re-poses a trained scene at time $t$ in three steps: it sorts the parents into handles, pinned and free parents, solves the motion of the parents on a graph, and updates the pose and corner warp of each Quad to follow this motion. Figure 6 illustrates the first two steps for an arm rotated about the shoulder.

**Graph.** The edit is solved on a deformation graph built from the trained Quads at time $t$. We evaluate the pose and the warped corners $\mathbf{c}_{p,k}(t)$ of every parent (Eq. (4)) and place one node at the centroid of each warped Quad, connected to its ten nearest neighbors. Parents whose children carry less than a tenth of the median opacity contribute little to the image, so we leave them out of the graph; their corners are moved by the same blend as those of the free parents.

**Handles, pinned and free parents.** An edit consists of a region, a pivot and a rigid transformation (Fig. 6, left). The *handles* are the parents whose centroid lies in the region, i.e. the whole part to be moved. The *pinned* parents are those farther than a radius $r$ from the pivot. All other parents are *free*; they lie around the joint, between the moved part and the rest of the scene.

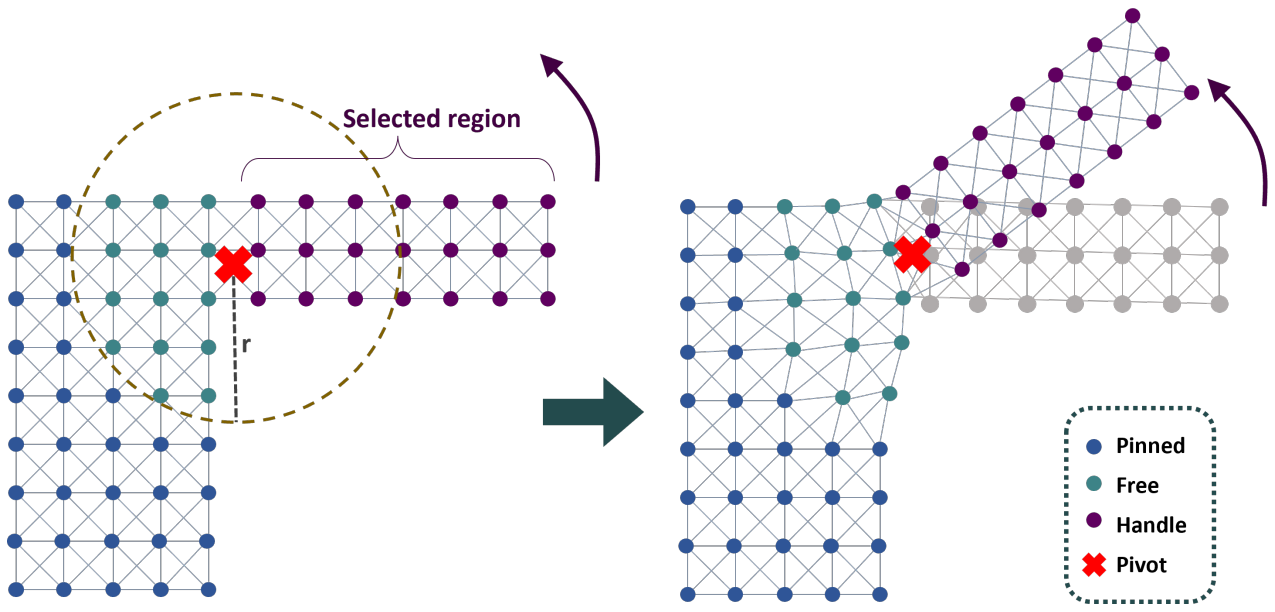


Figure 6. **Editing the parent graph**, illustrated on a torso and an arm; each node is the centroid of one parent. *Left:* the parents in the selected region are handles (purple), the parents farther than $r$ from the pivot (red cross) are pinned (blue), and all others are free (teal). *Right:* the handles are rotated about the pivot, the pinned parents stay in place, and the free parents are solved by as-rigid-as-possible deformation, so the arm turns as a whole and only the region around the joint deforms. Gray: the arm before the edit.

**Solving the graph.** The handles and the pinned nodes act as constraints: each handle node receives the edit transformation exactly, in position and rotation, and each pinned node keeps its position and rotation. The free nodes in between are solved by as-rigid-as-possible deformation [11]: their new positions and rotations are chosen so that the edges to their neighbors change as little as possible, apart from a rotation, i.e. so that each neighborhood moves as rigidly as the constraints allow. We alternate between fitting the best rotation of each node to its edges and solving a sparse linear system for all positions, for 30 iterations. Because the whole part to be moved is a handle, it turns rigidly about the pivot, and the deformation is confined to the free parents around the joint (Fig. 6, right).

**From nodes to Quads.** Only the free parents need a new corner warp: the corners of a handle receive the transformation exactly, so its warp is unchanged, and the pinned parents are untouched. With node $i$ at rest position $\mathbf{g}_i$, solved position $\mathbf{g}'_i$ and solved rotation $\mathbf{R}_i$, each corner of a free parent moves to

$$\tilde{\mathbf{c}}_{p,k} = \sum_{i \in \mathcal{N}_{p,k}} \omega_i \big( \mathbf{R}_i (\mathbf{c}_{p,k}(t) - \mathbf{g}_i) + \mathbf{g}'_i \big), \tag{19}$$

where $\mathcal{N}_{p,k}$ are the six nearest nodes. With $\mathbf{d}_i = \mathbf{g}'_i - \mathbf{g}_i$ the displacement of node $i$ and $\mathbf{d}_p$ that of the parent's own node, the weights are

$$\begin{aligned} \omega_i \propto\ & \exp\big( - \|\mathbf{c}_{p,k}(t) - \mathbf{g}_i\|^2 / (2\sigma^2) \big) \\ & \cdot \exp\big( - \|\mathbf{d}_i - \mathbf{d}_p\|^2 / (2\sigma^2) \big), \end{aligned} \tag{20}$$

normalized to sum to one, with $\sigma = 2s$ and $s$ the median distance between neighboring nodes. The first factor favors nearby nodes; the second favors nodes that move like the parent itself, which prevents blending across surfaces that separate, such as the two feet when one leg swings. The four new corners are generally not a rigid copy of the trained rectangle: near the joint, the blend stretches and shears it. They are split into a new pose, the rigid fit of Eq. (10), and a residual, which is written into the corner displacements by Eq. (11). The warped Quad then passes exactly through the new corners.

**Children.** A child is assigned to a parent when it is created, so after densification a child near a joint can lie closer to a neighboring Quad than to its own. Before an edit, we therefore update this assignment: each child within the edit radius that lies farther than a quarter of the median Quad half extent from its own Quad is re-attached to the closest of its eight nearest Quads, if that Quad is at least twice as close as its own; its local coordinates in the new Quad are chosen to reproduce its unedited position. This changes which Quad carries some children near the joint, but not the Quads themselves. After the edit, the children follow their Quad by Eqs. (7) and (9), as during training. Where an edit stretches a Quad, its children are stretched with it: at the local coordinates $(u_j, v_j)$ of a child, the tangent frames of the bilinear surface (Eq. (6)) before and after the edit give a linear map, and the two in-plane axes of the child are scaled by their length under this map; the thickness is unchanged. Without this scaling, stretched regions would open gaps between the children.

**Cost.** A solve takes 2 to 4 s on a CPU for 9k to 18k graph nodes and needs no retraining.

## 7.2. Comparison with SC-GS and D-MiSo

We compare our edits with those of SC-GS [3] and D-MiSo [13] on *Jumping Jacks* (arm, leg and head) and on one part of five more scenes. Every method receives the same region, pivot and rotation and is edited with its own procedure, trained models and code.

- *SC-GS* edits a trained model through its control nodes. As its editor does, we take its trained nodes at $t$, build its as-rigid-as-possible graph from the node trajectories, and move the nodes inside the region by the transformation. To give all methods the same constraints, we also fix the nodes farther than $r$ from the pivot. Its skinning then carries the Gaussians.
- *D-MiSo* is edited by moving a group of its Sub-Triangles, the mode its paper uses for moving limbs. In this mode, unselected triangles do not follow the edit, so we select the whole limb, from the joint to its end, apply the same pivot and transformation, and render with its own renderer.

Figure 7 shows three of the edits, each from two test views: the arm of *Mutant*, the arm of *Hook* and the head turn of *Stand Up*; the comparison on *Jumping Jacks* is in Fig. 5. The crops show the failure modes that the quantitative comparison below measures. SC-GS leaves blurred fringes along the moved limb, where its Gaussians blend the motion of nodes on both sides of the joint (*Mutant*, *Hook*). D-MiSo moves the selected triangles rigidly, so material around the joint that is not selected stays behind as dark streaks (the shoulder of *Hook*, the neck of *Stand Up*), and the moved part is not connected to the rest of the body. In our edits, the moved part stays attached to the body and keeps its texture, because the Quads around the joint stretch and bend with it.

**Quantitative comparison.** We measure the fringes and the detached material in image space, in the same way for all methods and without ground truth. Each method renders the 20 test views before and after the edit on a black and on a white background, which gives its opacity map $\alpha = 1 - (I_{\text{white}} - I_{\text{black}})$. *Detached* is the share of the opacity that lies outside the largest 8-connected component of $\{\alpha > 0.2\}$, after the edit minus before; it counts both material left at the old position and parts that separate from the body. *Fringe* is the growth of the half-transparent area ($0.05 < \alpha < 0.95$) after the edit, relative to before. Since the same edit creates new silhouette edges for every method, only the differences between methods are meaningful. Both measures are image-space proxies; the video on our project page shows every edit, so the reader can judge them directly.

Table 6. **Edit artifacts** over the 20 test views of each scene: detached opacity (%, after minus before) / fringe, the growth of the half-transparent area (%). Lower is better.

| Edit | SC-GS [3] | D-MiSo [13] | Ours |
| --- | --- | --- | --- |
| Jumping Jacks, arm | 0.07 / 20.7 | 0.01 / **6.7** | **0.00** / 9.2 |
| Jumping Jacks, leg | 0.02 / 14.6 | 0.58 / 22.7 | **0.00** / **3.1** |
| Jumping Jacks, head | 0.03 / 9.0 | **0.00** / **0.8** | 0.04 / 2.1 |
| Mutant, arm | **0.00** / 28.8 | 0.02 / **6.1** | **0.00** / 6.6 |
| T-Rex, tail | 0.43 / 7.3 | 1.16 / **0.4** | **0.00** / 3.1 |
| Stand Up, head | **0.00** / 22.5 | **0.00** / **15.4** | 0.08 / 17.4 |
| Hook, arm | **0.00** / 20.3 | 0.01 / 10.9 | **0.00** / **8.0** |
| Hell Warrior, arm | 0.04 / 33.4 | 1.07 / 33.2 | **0.03** / **19.4** |
| Mean | 0.07 / 19.6 | 0.36 / 12.0 | **0.02** / **8.6** |

On average, our edits detach the least opacity and add the least half-transparent area; ours is the only method that is lowest on average in both measures. Ours also has the lowest median fringe over the eight edits ($7.3\%$, against $8.8\%$ for D-MiSo and $20.5\%$ for SC-GS). SC-GS adds the most fringe on seven of the eight edits: with a few hundred nodes, each Gaussian blends the motion of nodes on both sides of a joint, and thin parts far from the nodes stay behind. D-MiSo moves the selected part rigidly, which keeps its interior free of smearing and gives it the lowest fringe on five edits, but leaves material outside the selection behind ($0.36\%$ of the opacity on average) and the moved part separates from the body at the joint. These measures compare complete editors: ours combines the residual warp with the displacement-aware blending, the re-attachment of children and their scaling (Sec. 7.1); Sec. 7.3 isolates the residual warp.

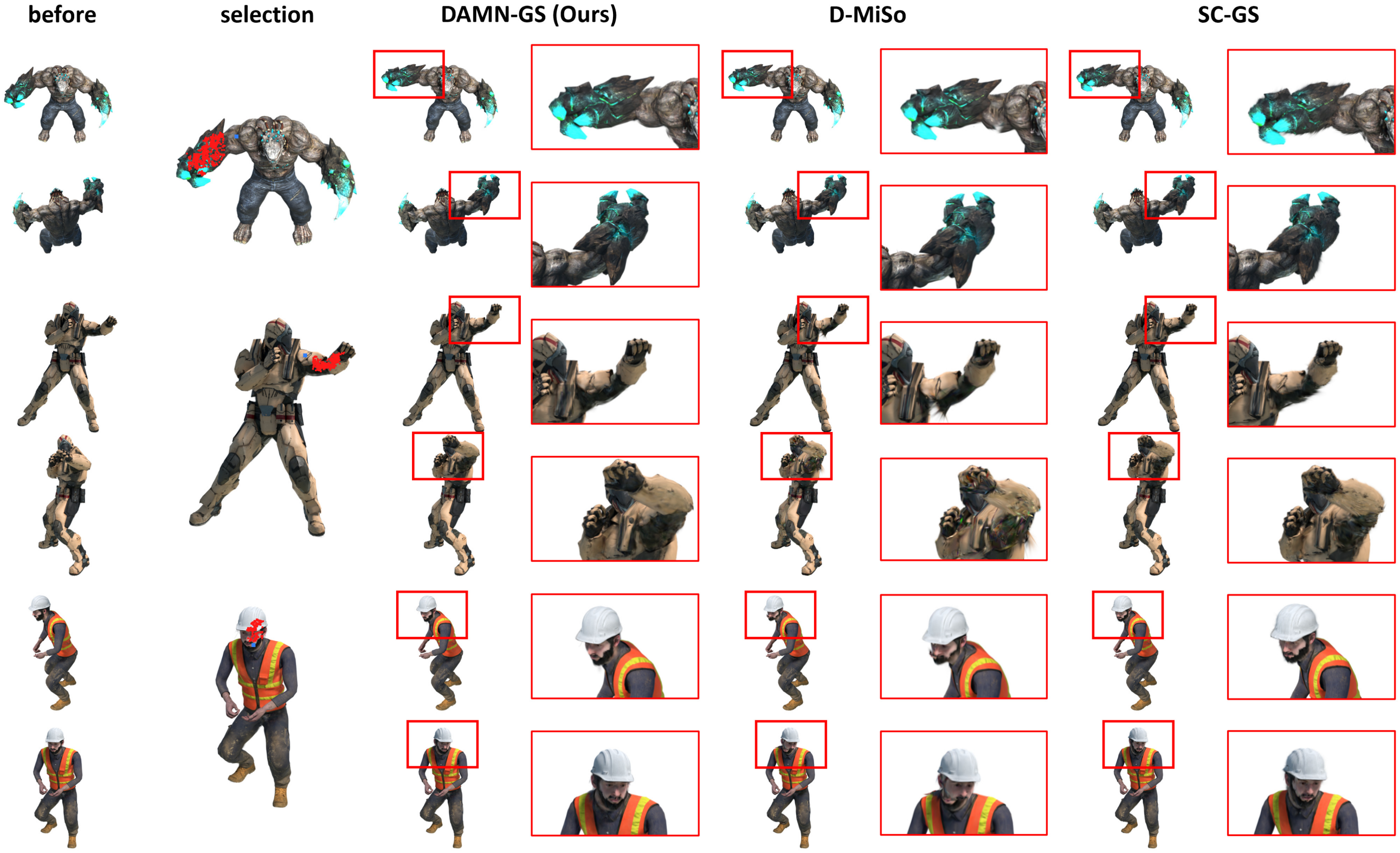


Figure 7. **Edits seen from two test views.** *Mutant* (arm), *Hook* (arm) and *Stand Up* (head turn). Columns: the frozen frame before the edit; the selection (red) and the pivot (blue); the edit with DAMN-GS, D-MiSo [13] and SC-GS [3], each with an enlarged crop of the region in the red box.

## 7.3. Bilinear residuals in motion editing

The reconstruction ablation in Sec. 11.1 shows that on D-NeRF, affine-only Quads recover nearly the same reconstruction quality as bilinear Quads. Here we test a complementary question: does the additional non-affine freedom help a trained reconstruction accommodate an edit? We isolate the deformation introduced by editing while preserving the Quad shape already learned during reconstruction.

**Controlled variants.** We repeat the three *Jumping Jacks* edits of Table 6 from the same trained reconstruction. The graph, handles, pinned parents and requested transformations are fixed. For each edit, we run the graph solve and corner blending once, then reuse the resulting target corners $\tilde{\mathbf{c}}_k$ for all variants. This comparison is internal to our editor; Table 6 compares our edits with the other methods.

For each free Quad, let $(R, \mathbf{t})$ be the least-squares rigid transformation from its pre-edit corners $\mathbf{c}_k^0$ to the targets, and let $\mathbf{r}_k = \tilde{\mathbf{c}}_k - (R\mathbf{c}_k^0 + \mathbf{t})$ be the remaining corner displacement. We compare three restrictions of this residual:

$$
\begin{aligned}
\text{Rigid:} \quad & \mathbf{c}_k^R = R\mathbf{c}_k^0 + \mathbf{t}, \\
\text{Affine residual:} \quad & \mathbf{c}_k^A = R\mathbf{c}_k^0 + \mathbf{t} + \mathbf{r}_k - \sigma_k \tau_k \, \mathbf{b}_3^r, \\
\text{Bilinear residual:} \quad & \mathbf{c}_k^B = R\mathbf{c}_k^0 + \mathbf{t} + \mathbf{r}_k = \tilde{\mathbf{c}}_k,
\end{aligned}
$$

where $\mathbf{b}_3^r = \frac{1}{4} \sum_l \sigma_l \tau_l \, \mathbf{r}_l$ and $(\sigma_k, \tau_k) \in \{\pm 1\}^2$ are the signs of corner $k$. The affine variant removes only the mixed term of the additional displacement and retains any bilinear shape already present in the trained Quad. The rigid variant preserves the entire pre-edit shape, and the bilinear variant reproduces all four target corners.

Handles and pinned parents are treated identically. Unlike in the editor of Sec. 7.1, the children are not re-attached: they keep their parents and local coordinates and follow the same transport and scaling rules, evaluated from each variant's own pre- and post-edit geometry, so the variants differ only in the form of the warp. The fringe values therefore differ slightly from our entries in Table 6.

Table 7. **Local adjacency under editing.** Distance distortion $D$ and opening $O$ between temporally stable corner pairs, normalized by the node spacing (mean / 95th percentile). All variants share the reconstruction, graph, constraints, target corners and evaluated pairs. R, A and B denote rigid, affine-residual and bilinear-residual editing. Lower is better.

| | | Distortion $D$ | | | Opening $O$ | | |
| --- | --- | --- | --- | --- | --- | --- | --- |
| Edit | Pairs | R | A | B | R | A | B |
| Arm, $30^\circ$ | 61 | 0.030 / 0.098 | 0.023 / 0.095 | **0.005 / 0.017** | 0.020 / 0.073 | 0.013 / 0.087 | **0.002 / 0.006** |
| Leg, $-20^\circ$ | 34 | 0.012 / 0.044 | 0.012 / 0.032 | **0.005 / 0.025** | 0.003 / 0.020 | 0.006 / 0.024 | **0.002 / 0.012** |
| Head, $35^\circ$ | 19 | 0.147 / 0.908 | 0.077 / 0.275 | **0.010 / 0.032** | 0.131 / 0.908 | 0.069 / 0.275 | **0.008 / 0.032** |

Table 8. **Sensitivity to edit magnitude.** Mean distance distortion, normalized by the node spacing, and joint-crop fringe growth (%). R, A and B denote rigid, affine-residual and bilinear-residual editing. Lower is better.

| | Mean distortion $D$ | | | Joint-crop fringe (%) | | |
| --- | --- | --- | --- | --- | --- | --- |
| Edit | R | A | B | R | A | B |
| Arm, $15^\circ$ | 0.014 | 0.010 | **0.002** | 17.1 | **16.7** | **16.7** |
| Arm, $30^\circ$ | 0.030 | 0.023 | **0.005** | 46.9 | **45.0** | 45.4 |
| Arm, $45^\circ$ | 0.046 | 0.038 | **0.007** | 67.2 | **63.8** | 65.0 |
| Leg, $-10^\circ$ | 0.007 | 0.006 | **0.003** | 2.1 | 2.1 | **2.0** |
| Leg, $-20^\circ$ | 0.012 | 0.012 | **0.005** | **6.0** | 6.1 | **6.0** |
| Leg, $-30^\circ$ | 0.019 | 0.017 | **0.007** | **13.0** | 13.3 | 13.3 |
| Head, $17.5^\circ$ | 0.064 | 0.023 | **0.007** | 4.3 | 4.4 | **4.0** |
| Head, $35^\circ$ | 0.147 | 0.077 | **0.010** | 12.2 | 12.3 | **11.1** |
| Head, $52.5^\circ$ | 0.236 | 0.138 | **0.019** | 20.7 | 20.5 | **18.5** |

**Local adjacency.** We measure distance changes between initially nearby corners of different Quads, relative to the node spacing $s$ of Sec. 7.1. Candidate pairs have a pre-edit distance below $s/2$ and involve at least one free Quad. Spatial proximity alone also includes distinct surfaces that approach and separate during the captured motion. We therefore keep the candidates whose corner distance differs from its value at the edit time by less than $s$ at each of 16 timestamps sampled over the sequence. This selection uses only the trained reconstruction and is shared by all variants. It keeps 61 of 500 candidates for the arm, 34 of 1072 for the leg and 19 of 146 for the head. These pairs measure temporally stable local adjacency; they are not explicit mesh connections. For each kept pair $(a, b)$ we report

$$D_{ab} = \frac{|d'_{ab} - d_{ab}|}{s}, \qquad O_{ab} = \frac{\max(0, d'_{ab} - d_{ab})}{s},$$

where $d_{ab}$ and $d'_{ab}$ are its pre- and post-edit distances. The distortion $D$ measures both compression and separation, and the opening $O$ only increasing separation.

Bilinear residuals give the lowest mean and 95th-percentile distortion and opening on all three edits (Table 7); relative to affine residuals, the mean distortion is $4.6\times$ lower on the arm, $2.4\times$ on the leg and $7.7\times$ on the head. The measure concerns distances between corners of different Quads, not the corner-fitting error, which is zero by construction for the bilinear variant: neighboring Quads receive different target displacements, so an exact fit of each Quad does not by itself keep them together. Bilinear residuals also give the lowest mean distortion on every edit when the temporal threshold is relaxed to $2s$ or $4s$ and when all spatial candidates are kept (500, 1072 and 146 pairs).

**Edit magnitude.** We repeat each edit at three magnitudes, keeping the region, pivot, graph and pinned parents unchanged; the arm's translation is scaled with its rotation. The same corner pairs are used throughout each sweep. Fringe growth is measured as in Table 6, in a square crop centered on the projected pivot, with a side of $0.3$ times the image width, shared by all variants.

Bilinear residuals give the lowest mean distortion at every magnitude, and their absolute advantage over both restricted variants grows within each sweep (Table 8). For the head, increasing the rotation from $17.5^\circ$ to $52.5^\circ$ raises mean distortion from $0.064$ to $0.236$ for rigid editing and from $0.023$ to $0.138$ for affine residuals, but only from $0.007$ to $0.019$ for bilinear residuals (Fig. 9). The fringe reduction relative to the better restricted variant grows from $0.3$ to $2.0$ points. Figure 8 shows where this happens: the measured pairs at the neck keep their distance with bilinear Quads, while rigid and affine Quads distort them, and the render differences concentrate along the same seam.

Bilinear residuals give the lowest mean distortion at every magnitude, and their advantage over both restricted variants grows with the magnitude of each edit (Table 8). In image space, the clearest effect is on the head turn, where the restricted variants distort the adjacency most: the reduction in joint-crop fringe relative to the better restricted variant grows from $0.3$ to $2.0$ points with the rotation, and the render differences concentrate along the neck seam (Fig. 8). On the arm and leg, the fringe of the three variants differs by at most $3.4$ points, without a consistent order. Affine deformation thus accounts for nearly all of the D-NeRF reconstruction gain, while the bilinear term improves reconstruction on Neu3D and reduces the measured adjacency distortion during editing.

## 7.4. Editable methods on a real scene

SC-GS [3] and D-MiSo [13] are the two methods in our comparison that support motion editing. Neither reports results on Neu3D. We therefore train both on *Sear Steak* with their official code.

**SC-GS.** SC-GS trains in 6.5 h, $4.1\times$ longer than DAMN-GS (1.6 h), and reaches 28.81 dB, 4.87 dB below ours (Table 9). Like DAMN-GS, SC-GS shares its motion: its deformation network is queried only at its control nodes,

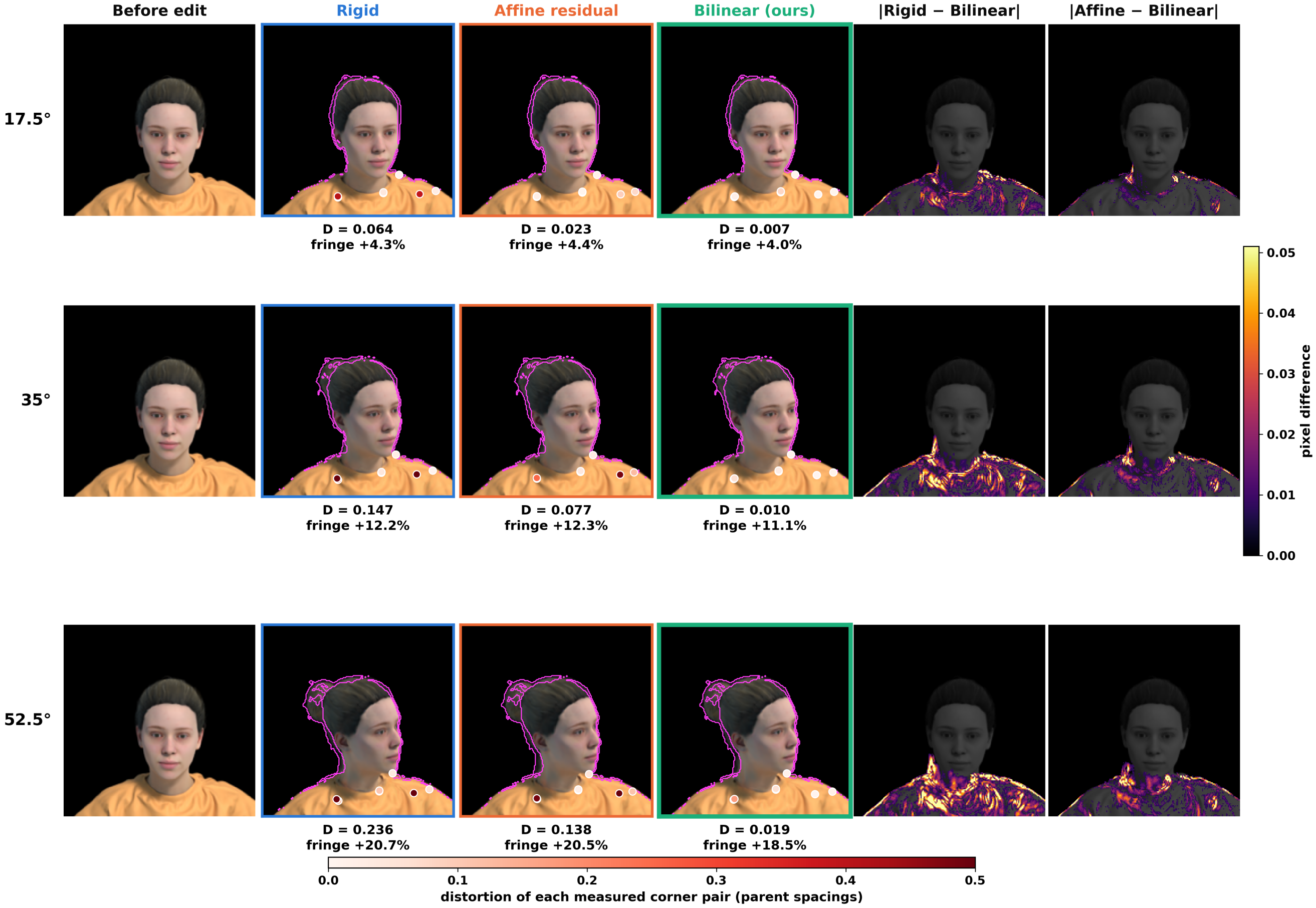


Figure 8. **Head turn at increasing rotation** (test view 0). Columns: the joint crop before the edit; after the edit with rigid, affine-residual and bilinear Quads; per-pixel difference of the rigid and affine renders to the bilinear one, on one shared scale. Dots mark the measured corner pairs, colored by their distortion; new half-transparent pixels are outlined in magenta. Below each crop: mean distortion $D$ and joint-crop fringe growth (Table 8).

and each Gaussian blends the transformations of its nearest nodes. The motion a region can follow therefore depends on how many nodes lie in it. On D-NeRF, all the nodes lie on the one object in the scene. On *Sear Steak*, its 512 (303 after training) nodes are spread over the whole kitchen, most of which never moves, and few of them reach the cook: four project onto his head, and only one of these lies in front of the blinds. SC-GS renders him and the dog blurred, while the static blinds and shelves stay sharp (Fig. 10, second row).

We therefore also train SC-GS with four times as many nodes. With 2048 (1,557 after training), 13 nodes project onto the head, and SC-GS renders the cook more sharply (Fig. 10, third row). It trains in 2.5 h and reaches 30.39 dB, 3.29 dB below ours (Table 9). It trains faster than with 512 nodes because it renders faster: with 512 nodes, its final model has many large, nearly transparent Gaussians (median opacity 0.01, against 0.21), which cover three times as many image tiles per view (64M against 20M Gaussian-tile pairs).

**D-MiSo.** With the settings of its D-NeRF experiments, D-MiSo stops at iteration 5k, the step that makes it editable. There, it turns each of its core Gaussians into a triangle that carries 25 sub-Gaussians, which start as copies of their core, at one corner of its triangle, with its colour, opacity and scale. On D-NeRF, D-MiSo keeps 1,344 to 8,395 core Gaussians at that step, hence 34k to 210k sub-Gaussians. On *Sear Steak*, it keeps 87,157, and the switch creates 2.2 million sub-Gaussians, ten times more than on any D-NeRF scene; at $1352 \times 1014$, its rasterizer then fails with an integer overflow when sizing its buffers. Its paper gives no settings for real scenes, so we cap the number of core Gaussians it keeps at that step to 20k: 500k sub-Gaussians, $2.4\times$ its largest D-NeRF scene. With this cap, it trains in 6.6 h, $4.1\times$ longer than DAMN-GS, and reaches 31.73 dB, 1.95 dB be-

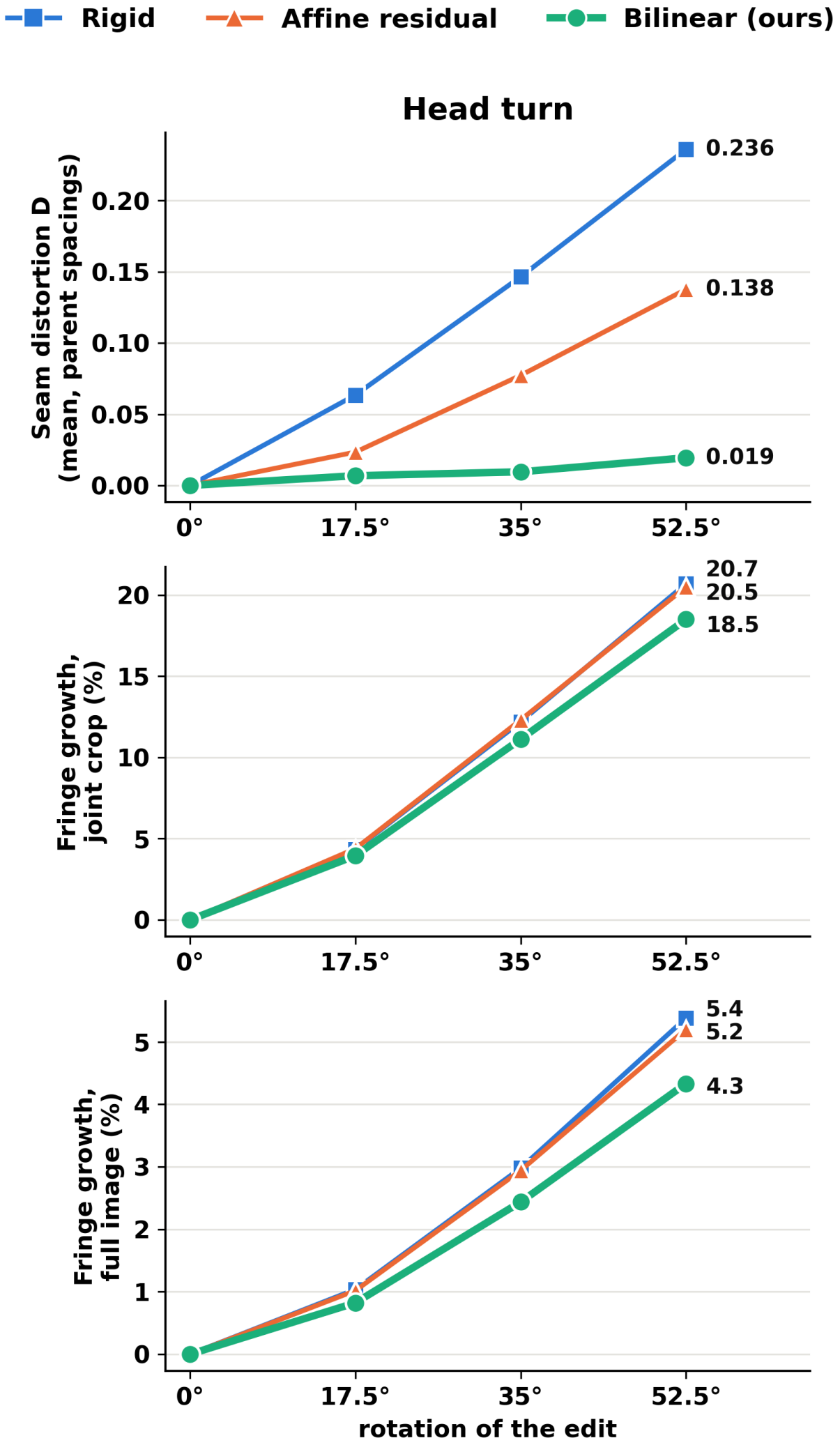


Figure 9. **Edit magnitude on the head turn.** Mean seam distortion and fringe growth in the joint crop and over the full image, against the rotation of the edit.

low ours. We use this model for the editing comparison.

Table 9. **Editable methods on Neu3D** *Sear Steak* (one A100, 300 frames, $1352 \times 1014$). Training time without data loading; PSNR of the final model on the held-out camera 00.

| Method | Training (h) | PSNR (dB) |
| --- | --- | --- |
| SC-GS [3], 512 nodes | 6.5 | 28.81 |
| SC-GS [3], 2048 nodes | 2.5 | 30.39 |
| D-MiSo [13], no cap (87k cores) | fails at iteration 5k | |
| D-MiSo [13], 20k cores | 6.6 | 31.73 |
| DAMN-GS (ours) | **1.6** | **33.68** |

**Editing.** All methods receive the same two edits of frame 150, seen from camera 00: the cook's head turned by $30^\circ$ about the vertical axis of the image, and raised by $25^\circ$ (Fig. 10). The selection is the rectangle around the head in that view. The pivot is at the neck. Fixed are what lies farther than 2.5 from it, and the torso below the collar (a rectangle of that view); the rest follows each method's own deformation, as in Sec. 7.2.

With 512 nodes, only one of the SC-GS nodes on the head lies in front of the blinds, so its edit reaches the head through that single node. The head does not follow it as a whole: it breaks up and smears, and Gaussians of other colours show through the face. With 2048 nodes, three nodes carry the edit and the head stays mostly in one piece, but it still tears: turned, it rotates little and smears on one side; raised, its top is torn away in streaks. D-MiSo moves the triangles of the selected head as one block and leaves the rest in place: its head stays in one piece in both edits, with a thin dark fringe at the edge of the hair when turned. DAMN-GS turns and raises the head as a whole, and the torso and the blinds stay in place.

## 7.5. Video

The video on our project page shows the motion edits of Sec. 7.2 in motion. It goes through the six edited D-NeRF scenes one by one: *Hook*, *Hell Warrior*, *Jumping Jacks*, *Mutant*, *Stand Up* and *T-Rex*. Each scene opens with the selection on the frozen frame, the selected region in red and an arrow giving the direction in which it moves. The same edit is then shown for DAMN-GS, SC-GS [3] and D-MiSo [13] side by side. Each method receives the same region, pivot and rotation, as in Sec. 7.2.

- *Orbit* (bottom row). The camera makes one full turn around the vertical axis while the edit is applied and released twice, so the edited part is seen from all sides, including views far from the training cameras.
- *Close-up* (top row). Above each orbit, an enlarged crop from the fixed test view in which the region was selected shows the edited part of the same method as the transformation ramps from zero to full and back.

The orbit shows whether the edited part stays attached to the body from every side. The close-up shows how the joint deforms, where the differences between the methods are largest (Fig. 7).

# 8. Evaluation Protocol

**Metrics.** Our models and the retrained baselines are scored on 8-bit renders with the evaluation code of 3DGS [4]: PSNR, SSIM and LPIPS with VGG features, and MS-SSIM on HyperNeRF.

- *D-NeRF*: the 20 test views of each scene. Renders and ground truth are on a black background, with the ground truth composited through its alpha matte.

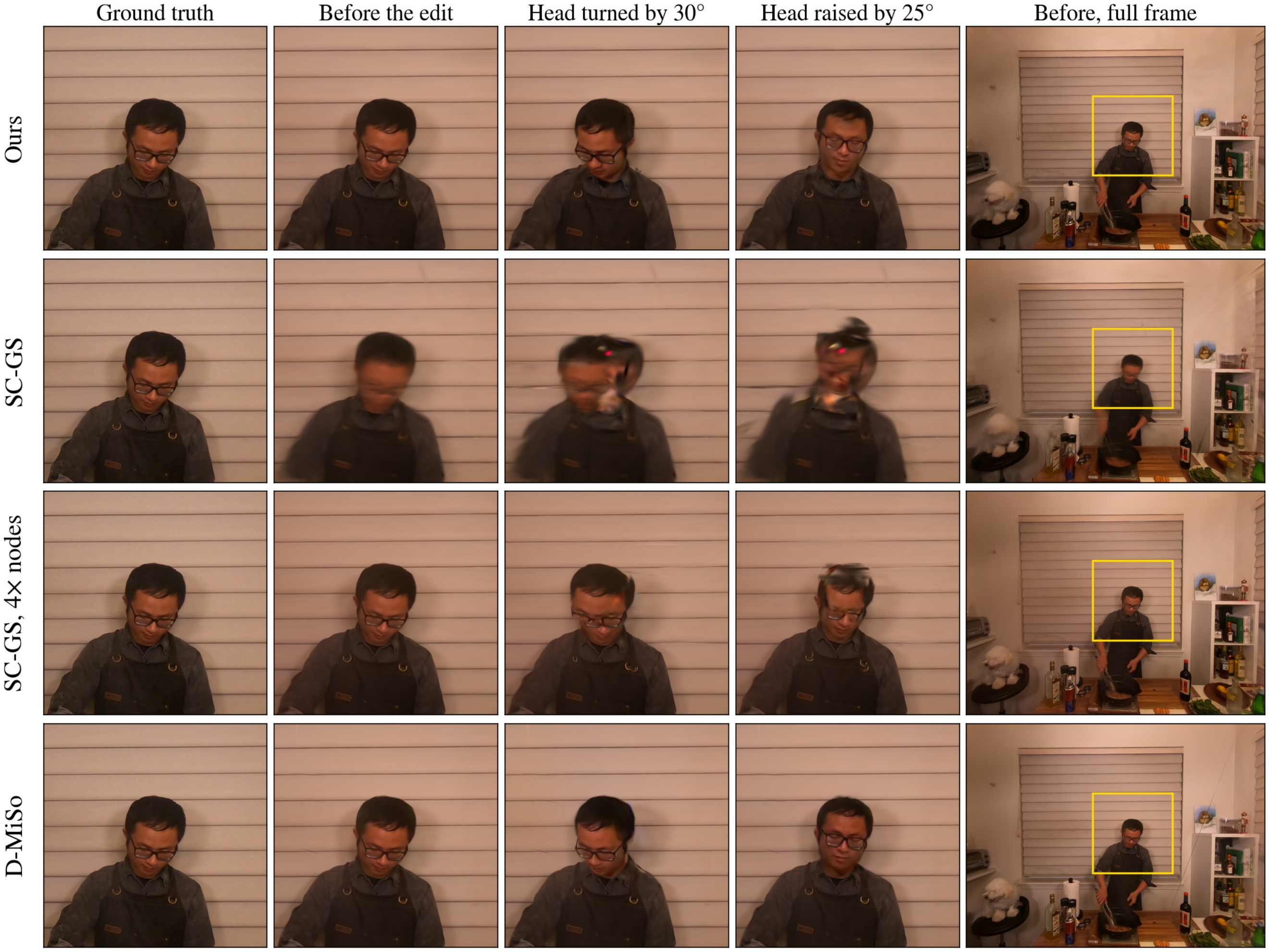


Figure 10. **Editing a real scene** (Neu3D *Sear Steak*, frame 150, camera 00), for DAMN-GS, SC-GS [3] with its default 512 control nodes and with 2048, and D-MiSo [13] with 20k core Gaussians (top to bottom). The first four columns show the head (the box in the last column): ground truth, the frame before the edit, the head turned by $30^\circ$, and the head raised by $25^\circ$. All get the same selection, pivot and fixed region.

- *Neu3D*: following 4D-GS [14], the first 300 frames of each camera at $1352 \times 1014$; camera 00 is held out for testing and the others are used for training. Metrics use full frames.
- *HyperNeRF*: the test camera of the four vrig scenes at $536 \times 960$, scored with PSNR and MS-SSIM as in 4D-GS [14].

**Baselines.** Two protocols are used. *Retrained baselines:* on D-NeRF, every baseline, and on HyperNeRF, Grid4D, is retrained with its official code and configuration on the same data as ours, on HyperNeRF from the same initial points, and scored with the same code as our models. The retrained Grid4D matches its published mean PSNR on both datasets ($41.96$ against $42.00$ dB on D-NeRF and $25.51$ against $25.50$ dB on HyperNeRF). Other scores can differ from the papers where their protocols differ; SC-GS, for example, reports its D-NeRF results at $400 \times 400$, and D-MiSo compares against these values. *Published results:* for 4D-GS on HyperNeRF and for both baselines on Neu3D, we use the results of their papers, computed with each paper's own evaluation code; on Neu3D, we average their per-scene results over the six scenes.

# 9. Additional Results

## 9.1. Region-split evaluation on D-NeRF

To see where the differences to Grid4D arise, we split the test pixels of each scene into the interior of the object, a band around its silhouette and the background, using the ground-truth alpha matte (Table 10). For this split, both

methods are rendered again on a black background with the same pipeline.

Our interior PSNR is higher on all seven scenes, by $0.92$ dB on average, with the largest gains on *Hook*, *Jumping Jacks* and *Mutant*. On the silhouette band, Grid4D is ahead by $0.48$ dB on average, mainly because of *Bouncing Balls* ($-4.82$ dB); on the other six scenes our silhouette PSNR is higher by $0.24$ dB on average. The background exceeds $52$ dB on every scene and, except on *Bouncing Balls*, contributes little to the full-frame difference.

Table 10. **Region-split PSNR on D-NeRF**, ours / Grid4D. Both methods are rendered again on a black background with the same pipeline; *Full*: mean of the per-view PSNRs, as in Table 1. Masks from the ground-truth alpha matte: interior (object eroded by 5 px), silhouette band ($\pm 5$ px) and background; squared error pooled over the 20 test views. $\infty$: no error.

| Scene | Full | Interior | Silhouette | Background |
|---|---|---|---|---|
| Bouncing Balls | 41.36 / 42.25 | 39.42 / 38.95 | 24.27 / 29.09 | 52.40 / 77.63 |
| Hell Warrior | 42.77 / 42.76 | 34.36 / 34.15 | 32.83 / 33.09 | 87.75 / 92.92 |
| Hook | 40.27 / 38.91 | 30.88 / 28.81 | 28.58 / 27.28 | 72.71 / 64.06 |
| Jumping Jacks | 40.50 / 39.23 | 33.74 / 32.05 | 25.07 / 24.84 | 88.33 / 80.31 |
| Mutant | 44.71 / 43.99 | 36.07 / 35.08 | 33.97 / 33.38 | $\infty$ / 98.13 |
| Stand Up | 47.37 / 46.44 | 38.06 / 37.22 | 33.60 / 33.59 | 92.11 / 89.38 |
| T-Rex | 40.18 / 40.11 | 33.18 / 33.03 | 27.68 / 28.08 | 82.48 / 83.68 |
| Mean | 42.45 / 41.96 | 35.10 / 34.18 | 29.43 / 29.91 | – |

**Error maps.** Figure 11 shows where the errors lie, on one test view of each of four articulated characters. The two error maps of a row share one color scale, and the last column shows their difference: blue where our error is lower, red where Grid4D's is.

Inside the moving bodies the difference is mostly blue, in line with the interior gains in Table 10.

***Bouncing Balls.*** This is the only D-NeRF scene on which DAMN-GS trails Grid4D ($-0.89$ dB, Table 1). The interiors of the balls are reconstructed better than by Grid4D ($+0.47$ dB); the difference lies on the silhouette band ($-4.82$ dB), which covers $1.1\%$ of the pixels, and in faint floaters around the balls. The billboards alone reach $42.23$ dB on this scene, level with Grid4D (Table 23), and it is the only scene on which adding children lowers the PSNR: its smooth, uniformly colored balls leave the children little appearance to add, while their fast, squashing outlines are traced by children that move with their Quad.

## 9.2. Results on Neu3D

Table 11 compares DAMN-GS with the per-scene results published by 4D-GS and Grid4D. DAMN-GS achieves the highest mean PSNR and, with 4D-GS, the highest mean SSIM. It has the highest PSNR on *Cook Spinach*, *Flame Steak* and *Sear Steak*, and the highest SSIM, alone or tied, on every scene except *Cut Beef*.

Figure 12 compares DAMN-GS with 4D-GS [14] and Grid4D [15] on the held-out camera 00 of the six Neu3D scenes. All methods are trained on the same frames and rendered at $1352 \times 1014$; for each scene, the three methods are shown at the same timestamp, and the insets enlarge the moving person and the objects they handle.

In *Cook Spinach*, 4D-GS and Grid4D blur the leaves in the pan into smooth green patches, while ours keeps their individual shapes. In *Cut Beef*, the tongs are ghosted in Grid4D's render, and the sliced meat on the board keeps its edges in ours. The torch in *Flame Salmon* and *Flame Steak* is smeared by 4D-GS; Grid4D and ours both recover it, with a sharper nozzle and flame in ours on *Flame Steak*. On *Sear Steak* and *Coffee Martini*, all three methods are close: the face, the glasses and the shaker are slightly sharper in ours, and the scenery behind the window in *Coffee Martini* is better resolved by Grid4D and ours than by 4D-GS.

## 9.3. Qualitative results on HyperNeRF

Figure 13 shows that the differences lie in the moving parts. On *3D Printer*, DAMN-GS recovers the thin filament that feeds the moving print head, which 4D-GS loses and Grid4D reconstructs only near the head. On *Broom*, the fast-moving broom head is smeared by 4D-GS and dissolves into a vertical streak with Grid4D, while DAMN-GS keeps its shape and position, although its bristles remain blurred. On *Chicken*, DAMN-GS keeps the rim of the upper shell sharp, where Grid4D smears it and 4D-GS blurs the whole region. On *Peel Banana*, the hand is scattered with floaters in 4D-GS and its fingers merge with Grid4D, while DAMN-GS separates the fingers and the outline of the banana.

## 9.4. Further shared-motion methods

Several methods share motion among many Gaussians. DAMN-GS differs in what it shares: a surface patch that deforms, rather than a rigid group or a blend of control points. A Quad therefore moves its children non-rigidly without per-Gaussian queries, and an edit re-poses it without blending. This section compares DAMN-GS with the published results of the closest methods.

**Editable methods on real captures.** SC-GS [3] blends the motion of several control points for every Gaussian, and D-MiSo [13] moves groups of triangles rigidly. In DAMN-GS, every child belongs to one Quad, and the Quads around a joint stretch and bend with the edit. This gives the fewest edit artifacts on average (Table 6), without a cost in reconstruction on real captures. Neither SC-GS nor D-MiSo reports results on HyperNeRF or Neu3D. SC-GS notes that inaccurate camera poses can make its reconstruction fail

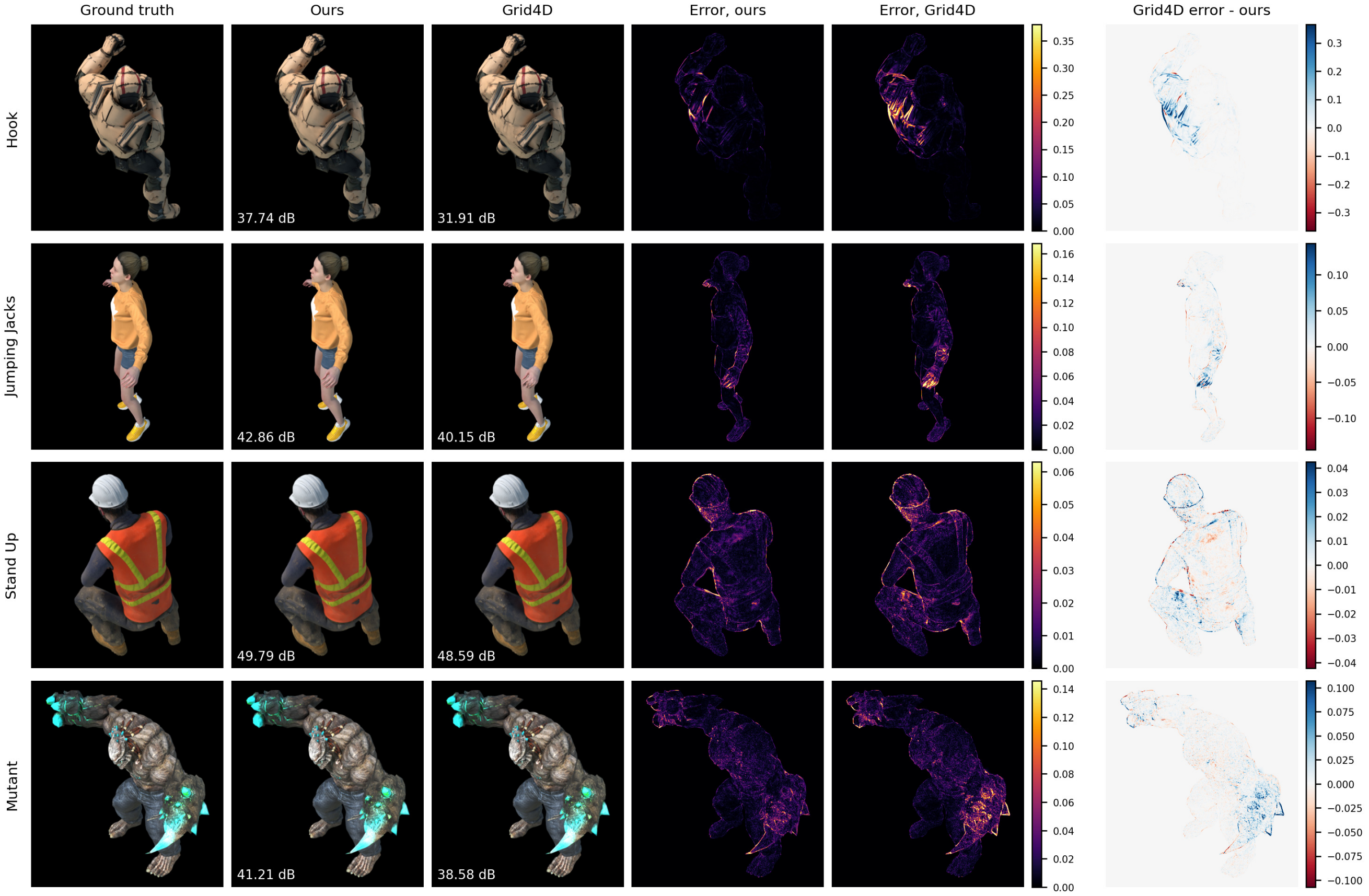


Figure 11. **Error maps on D-NeRF**, DAMN-GS vs. Grid4D [15], on one test view of *Hook*, *Jumping Jacks*, *Stand Up* and *Mutant*, cropped to the object. Columns: ground truth; the renders of both methods with their PSNR on this view; the per-pixel error of each method (RMS over the color channels), on a common scale per row; and Grid4D's error minus ours, blue where our error is lower.

Table 11. **Per-scene comparison on Neu3D** [8]. Baseline values are the published results of 4D-GS and Grid4D.

| | **Coffee Martini** | | **Cook Spinach** | | **Cut Beef** | | **Flame Salmon** | | **Flame Steak** | | **Sear Steak** | | **Mean** | |
|---|---|---|---|---|---|---|---|---|---|---|---|---|---|---|
| **Method** | PSNR↑ | SSIM↑ | PSNR↑ | SSIM↑ | PSNR↑ | SSIM↑ | PSNR↑ | SSIM↑ | PSNR↑ | SSIM↑ | PSNR↑ | SSIM↑ | PSNR↑ | SSIM↑ |
| 4D-GS [14] | 27.34 | **0.905** | 32.46 | 0.949 | 32.90 | **0.957** | **29.20** | **0.917** | 32.51 | 0.954 | 32.49 | 0.957 | 31.15 | **0.940** |
| Grid4D [15] | **28.30** | 0.898 | 32.58 | 0.948 | **33.22** | 0.950 | 29.12 | 0.908 | 32.56 | 0.955 | 33.16 | 0.957 | 31.49 | 0.936 |
| **DAMN-GS (ours)** | 27.78 | **0.905** | **32.74** | **0.950** | 33.08 | 0.952 | 28.92 | **0.917** | **33.49** | **0.958** | **33.68** | **0.959** | **31.62** | **0.940** |

on HyperNeRF, and in two later evaluations on the vrig scenes, by EDGS [6] and Mango-GS [2], it reaches 24.6 and 23.6 dB, below 4D-GS (25.2 dB) in both. DAMN-GS reaches 25.95 dB on these scenes, above 4D-GS and, on every scene, above Grid4D (Table 2), and on Neu3D it has the highest mean PSNR against the published results of 4D-GS and Grid4D (Table 11).

## 10. Efficiency

**Scope.** The speed and storage comparisons in this section are controlled: Grid4D uses the same deformation field as DAMN-GS and is scored with the same evaluation, so the two differ only in where the field is queried, once per Gaussian or once per parent. The measured differences therefore come from sharing the motion, not from a different field or network, and the same choice applies to other fields (Sec. 11.3). Methods that share motion in other ways, such as SC-GS [3] and D-MiSo [13], also differ in their networks, renderers and training schedules; we compare their training time with ours at the end of this section (Table 15) and their accuracy on a real scene in Sec. 7.4.

**Protocol.** All timings are measured on a single NVIDIA A100 GPU.

- *Field time.* The deformation field is evaluated in one batch for all the points it moves, as for a rendered frame:

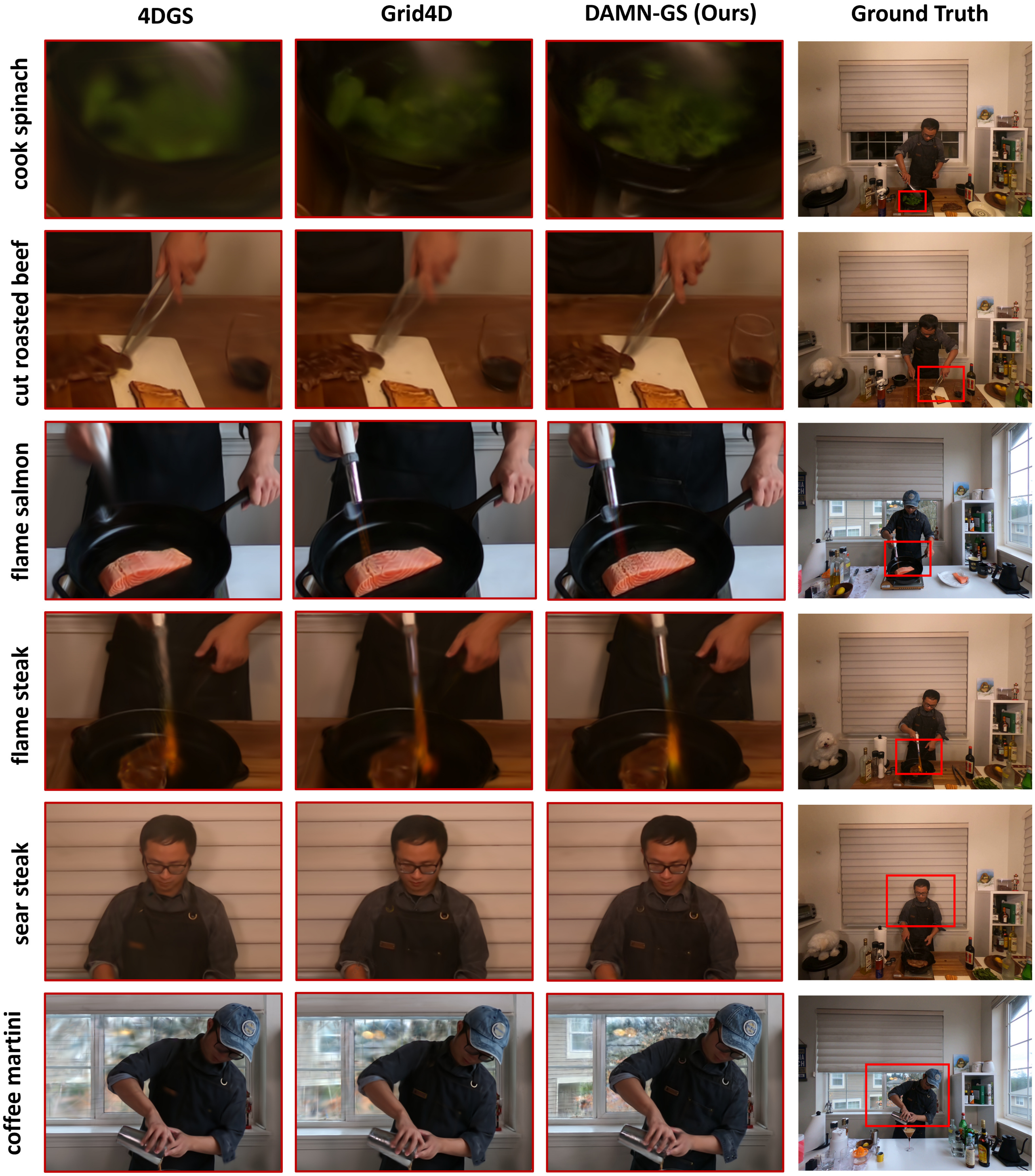


Figure 12. **Qualitative comparison on Neu3D** (held-out camera 00). From left to right: 4D-GS [14], Grid4D [15], DAMN-GS and the ground truth, where the red box marks the enlarged region. Per scene, all methods are shown at the same timestamp.

our parents, and Grid4D's Gaussians. Our static Gaussians on Neu3D do not query the field. After 10 warm-up passes, which absorb one-time costs such as kernel compilation and memory allocation, we time 100 passes at

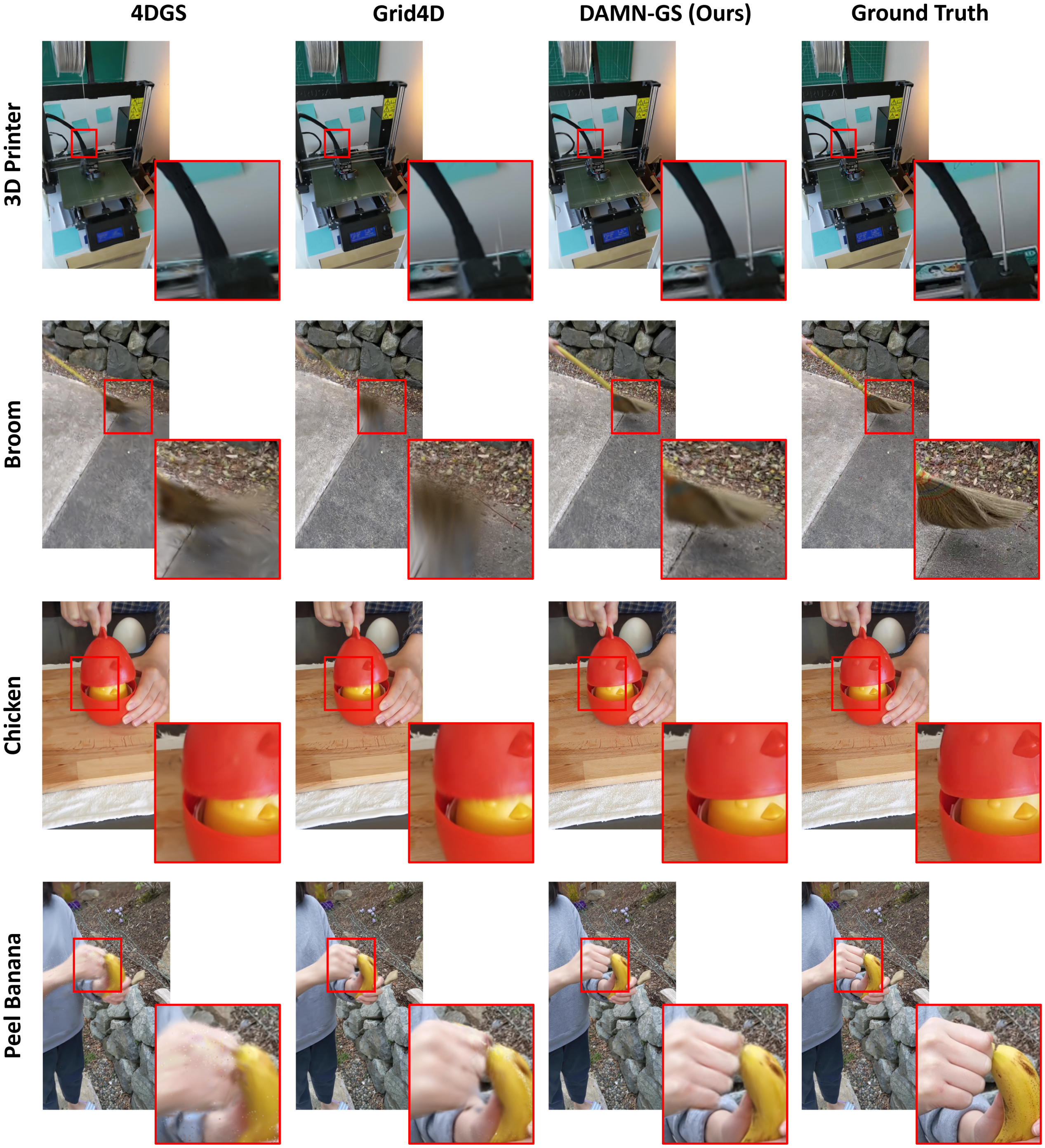


Figure 13. **Qualitative comparison on HyperNeRF.** One test view per scene; the red box is enlarged at the bottom right.

each of ten timestamps evenly spaced in $[0.05, 0.95]$ with CUDA events and report the median. The training-only smoothness regularizer of the field is disabled for both methods, as at render time.

- *Frame time.* The deformation step and the rasterization of every test view, averaged over the views, after one warm-up pass and over two timed passes. For the spline models, spline evaluation replaces the field query. Transfers to

the GPU and metric computation are outside the timed region.

- *Storage.* Everything needed to render the trained model: for ours, the parents, the children, the corner coefficients, the field and, on Neu3D, the static background; for Grid4D, the Gaussians and the field.

**Field evaluation.** Table 12 lists the field queries and the field time per frame for every scene; the means are quoted in Sec. 4.5. The query reduction depends on how many Gaussians Grid4D needs for a scene: from $3.8\times$ on *Hell Warrior*, which Grid4D represents with few Gaussians, to $20.4\times$ on *Bouncing Balls*. Our field time stays between 0.57 and 0.70 ms on every scene, because the number of parents varies little (9k to 18k). Grid4D's field time grows with its number of Gaussians, from 1.67 to 4.63 ms.

Table 12. **Field evaluation cost per scene.** Field queries and field time (median, ms) per rendered frame. Speedups concern field evaluation only. Mean rows: ratios of the means.

| | Field queries | | | Field time (ms) | | |
|---|---|---|---|---|---|---|
| Scene | Ours | Grid4D | Ratio | Ours | Grid4D | Speedup |
| *D-NeRF* | | | | | | |
| Bouncing Balls | 9.2k | 188k | $20.4\times$ | 0.57 | 4.02 | $7.1\times$ |
| Hell Warrior | 18.3k | 70k | $3.8\times$ | 0.70 | 1.67 | $2.4\times$ |
| Hook | 12.8k | 216k | $17.0\times$ | 0.64 | 4.52 | $7.0\times$ |
| Jumping Jacks | 9.0k | 134k | $15.0\times$ | 0.58 | 2.62 | $4.5\times$ |
| Mutant | 14.6k | 221k | $15.1\times$ | 0.69 | 4.04 | $5.9\times$ |
| Stand Up | 12.0k | 110k | $9.2\times$ | 0.60 | 2.23 | $3.7\times$ |
| T-Rex | 12.6k | 255k | $20.3\times$ | 0.64 | 4.63 | $7.3\times$ |
| **Mean** | 12.6k | 171k | $13.5\times$ | 0.63 | 3.39 | $5.4\times$ |
| *Neu3D* | | | | | | |
| Coffee Martini | 9.8k | 132k | $13.5\times$ | 0.60 | 2.89 | $4.8\times$ |
| Cook Spinach | 12.5k | 195k | $15.6\times$ | 0.66 | 3.86 | $5.9\times$ |
| Cut Beef | 10.8k | 166k | $15.3\times$ | 0.59 | 3.35 | $5.7\times$ |
| Flame Salmon | 9.8k | 133k | $13.6\times$ | 0.60 | 2.61 | $4.3\times$ |
| Flame Steak | 12.3k | 191k | $15.5\times$ | 0.60 | 4.24 | $7.0\times$ |
| Sear Steak | 13.3k | 192k | $14.5\times$ | 0.62 | 3.82 | $6.1\times$ |
| **Mean** | 11.4k | 168k | $14.7\times$ | 0.61 | 3.46 | $5.7\times$ |

**Rendering time.** The time of a frame depends on the number of Gaussians that are drawn. For a fair comparison, we therefore also train our models with a similar number of children as Grid4D has Gaussians. With a similar number of Gaussians, a complete frame is faster on every D-NeRF scene, 4.21 against 5.82 ms on average, $1.38\times$ faster or 28% less frame time (238 against 172 FPS; Table 13).

**Detail without field queries.** In DAMN-GS, adding Gaussians adds appearance detail but no field queries and no temporal parameters: the children are carried by their parents in closed form, at a cost linear in their number (Sec. 11.2), so the number of field queries stays one per parent, and the motion to be learned does not grow with the number of Gaussians. In a per-Gaussian method such as Grid4D, every added Gaussian is one more field query per frame and one more trajectory the field has to fit. Table 13 compares the two methods at two numbers of Gaussians. At Grid4D's number, our models capped accordingly are 0.31 dB higher on average, $1.38\times$ faster and of similar size (88.4 against 90.8 MiB). At our number, Grid4D retrained with as many Gaussians does not gain from them: its PSNR drops from 41.96 to 41.78 dB on average, and its frame time grows $1.54\times$, to 8.96 ms, because it now queries the field 296k times per frame. Our models of Table 1 draw the same number of Gaussians with 12.6k queries, $23\times$ fewer; they are 0.67 dB higher and $1.45\times$ faster (6.20 ms), at the same storage (119.4 against 120.4 MiB). Our models thus offer two operating points (Table 13): at Grid4D's number of Gaussians, they are both more accurate and faster than official Grid4D; at our default number, they add 0.49 dB over official Grid4D for 0.38 ms more per frame and remain $1.45\times$ faster than Grid4D with as many Gaussians.

**Quality against the number of Gaussians.** Grid4D was densified by lowering its densification threshold, so its lack of gain could come from that setting rather than from the representation. We therefore add a third, larger budget and obtain it the same way for both methods: about $1.5\times$ our number of Gaussians on average, reached for Grid4D by a lower densification threshold and for DAMN-GS by a lower child densification threshold, with the children capped at the target. All other settings are those of Table 13, and both methods are scored as in Table 1. Figure 14 shows PSNR against the number of Gaussians for every scene, and Table 14 gives the largest budget.

Densification does not reach an exact count, so the budgets are matched on average (450k against 437k) but differ per scene, by up to 19% on *T-Rex*. On *Bouncing Balls*, the lower child threshold adds fewer children than targeted (246k, $1.3\times$): its uniformly colored balls need little appearance detail, and PSNR is unchanged (41.36 dB).

Obtained the same way, the extra Gaussians affect the two methods in opposite directions (Fig. 14): on average, each step raises our PSNR and lowers Grid4D's. From the budget of Table 13 to the largest one, DAMN-GS gains 0.20 dB on average and up to 0.35 dB, while Grid4D loses 0.15 dB on average and up to 0.41 dB (Table 14). The advantage of our method therefore grows with the number of Gaussians, from $+0.31$ dB at Grid4D's number to $+0.67$ dB at ours and $+1.03$ dB at the largest budget. It is as large on *Hell Warrior*, *Mutant* and *Stand Up* ($+1.00$, $+1.09$ and $+1.30$ dB), where our models have fewer Gaussians than Grid4D. Under the same densification procedure, additional Gaussians therefore improve DAMN-GS, while Grid4D shows no corresponding gain. This agrees with the

Table 13. **Quality, field queries, storage and frame time at two numbers of Gaussians** (D-NeRF). Left: our models with the children capped at Grid4D's number of Gaussians; the parent cap is unchanged, so they have the same 12.6k parents as the full models. Grid4D with its official configuration. Right: our models of Table 1 against Grid4D retrained with a lower densification threshold to reach the same number of Gaussians. $\Delta$PSNR: ours minus Grid4D. Queries: field queries per frame. Storage includes the 50.5 MiB field of both methods. Last row: our models with the field replaced by explicit trajectories ($M{=}32$, Sec. 3.4; Table 21).

| **Scene** | **At Grid4D's number of Gaussians** | | | **At our number of Gaussians** | | | |
|---|---|---|---|---|---|---|---|
| | $\Delta$PSNR (dB) | Model (MiB) ours / Grid4D | Frame (ms) ours / Grid4D | $\Delta$PSNR (dB) | Queries ours / Grid4D | Model (MiB) ours / Grid4D | Frame (ms) ours / Grid4D |
| Bouncing Balls | −0.96 | 94.0 / 95.0 | 6.44 / 7.30 | −0.88 | 9.2k / 188k | 94.0 / 95.0 | 6.42 / 7.34 |
| Hell Warrior | −0.08 | 67.2 / 66.9 | 2.67 / 3.30 | +0.41 | 18.3k / 313k | 121.7 / 124.4 | 5.86 / 8.99 |
| Hook | +1.25 | 101.5 / 101.6 | 4.56 / 6.98 | +1.46 | 12.8k / 331k | 126.7 / 128.7 | 6.01 / 9.27 |
| Jumping Jacks | +1.12 | 75.4 / 82.2 | 3.12 / 4.57 | +1.93 | 9.0k / 202k | 99.4 / 98.3 | 4.95 / 6.89 |
| Mutant | +0.46 | 96.3 / 102.6 | 4.04 / 6.58 | +0.74 | 14.6k / 347k | 129.9 / 132.6 | 5.94 / 9.78 |
| Stand Up | +0.30 | 74.7 / 76.6 | 3.04 / 4.00 | +0.95 | 12.0k / 327k | 125.2 / 127.9 | 6.45 / 9.49 |
| T-Rex | +0.07 | 110.1 / 110.7 | 5.58 / 8.03 | +0.08 | 12.6k / 361k | 139.1 / 135.9 | 7.78 / 10.98 |
| **Mean** | +0.31 | 88.4 / 90.8 | 4.21 / 5.82 | +0.67 | 12.6k / 296k | 119.4 / 120.4 | 6.20 / 8.96 |
| **Mean, explicit trajectories** | −0.07 | 58.0 / 90.8 | 3.98 / 5.82 | +0.31 | – | 89.0 / 120.4 | 5.89 / 8.96 |

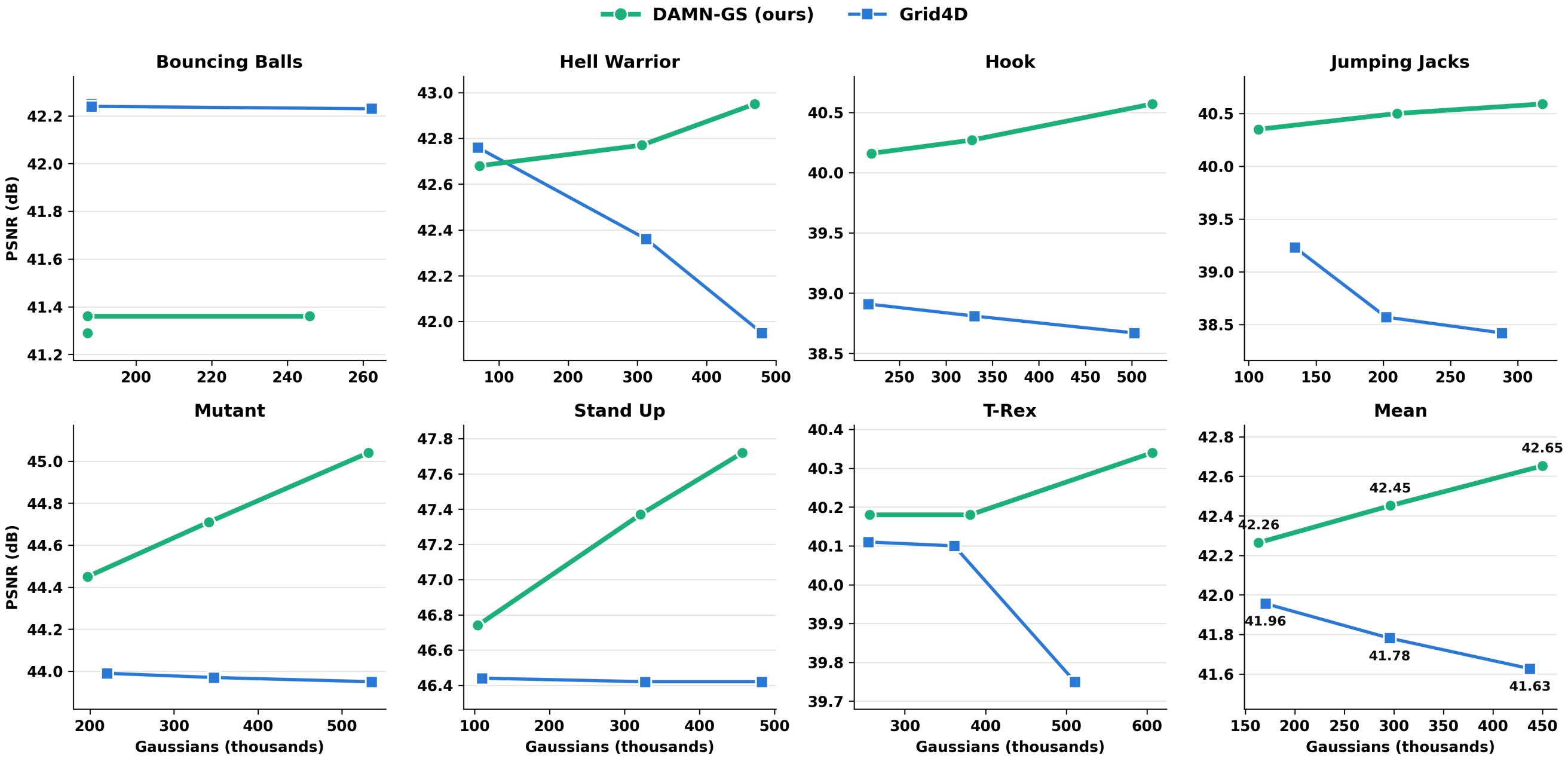


Figure 14. **PSNR against the number of Gaussians** on D-NeRF, per scene and on average. Grid4D (blue): official configuration, densified to our number of Gaussians, and densified to about $1.5\times$ that. Ours (green): capped at Grid4D's number, the models of Table 1, and about $1.5\times$ their number. Both methods are scored as in Table 1.

design: our extra Gaussians add appearance detail on parents whose motion is already fitted, while each of Grid4D's adds a trajectory that its field has to fit from the same training views.

**Training time.** SC-GS [3] and D-MiSo [13], the two editable methods in our comparison, move their Gaussians through a shared set of carriers: SC-GS through a few hundred control nodes, D-MiSo through core Gaussians that each carry 25 sub-Gaussians. Table 15 compares their training times with ours on the same A100. Averaged over the seven D-NeRF scenes, DAMN-GS trains in 63 min, against 76 min for SC-GS and 149 min for D-MiSo: $1.2\times$ faster than SC-GS and $2.4\times$ faster than D-MiSo. On Neu3D *Sear Steak*, DAMN-GS trains in 1.6 h, against 2.5 h and 6.5 h for SC-GS with 2048 and 512 nodes, and 6.6 h for D-MiSo with

Table 14. **The largest budget**, about $1.5\times$ our number of Gaussians, reached for both methods by a lower densification threshold. $\Delta$: ours minus Grid4D. Change: PSNR change from the budget of Table 13 (right).

| | Ours | | Grid4D | | | Change | |
|---|---|---|---|---|---|---|---|
| **Scene** | Gauss. | PSNR | Gauss. | PSNR | $\Delta$ | Ours | Grid4D |
| Bouncing Balls | 246k | 41.36 | 262k | 42.23 | −0.87 | 0.00 | −0.01 |
| Hell Warrior | 470k | 42.95 | 480k | 41.95 | +1.00 | +0.18 | −0.41 |
| Hook | 522k | 40.57 | 503k | 38.67 | +1.90 | +0.30 | −0.14 |
| Jumping Jacks | 318k | 40.59 | 288k | 38.42 | +2.17 | +0.09 | −0.15 |
| Mutant | 531k | 45.04 | 535k | 43.95 | +1.09 | +0.33 | −0.02 |
| Stand Up | 457k | 47.72 | 483k | 46.42 | +1.30 | +0.35 | 0.00 |
| T-Rex | 606k | 40.34 | 511k | 39.75 | +0.59 | +0.16 | −0.35 |
| **Mean** | 450k | 42.65 | 437k | 41.63 | +1.03 | +0.20 | −0.15 |

Table 15. **Training time on D-NeRF** in minutes, on one A100. SC-GS, D-MiSo and Grid4D: wall-clock time of the training loop in their logs, with the test evaluations they run by default. Grid4D, densified: densified to our number of Gaussians as in Table 13.

| Method | BB | HW | Hook | JJ | Mutant | SU | T-Rex | Mean |
|---|---|---|---|---|---|---|---|---|
| SC-GS [3] | 152 | 62 | 72 | 72 | 57 | 46 | 72 | 76 |
| D-MiSo [13] | 104 | 209 | 181 | 123 | 150 | 122 | 154 | 149 |
| Grid4D [15] | 58 | 28 | 67 | 45 | 77 | 37 | 85 | 57 |
| Grid4D, densified | 58 | 97 | 104 | 67 | 153 | 107 | 123 | 101 |
| DAMN-GS (ours) | 74 | 57 | 72 | 54 | 58 | 60 | 68 | 63 |

its core Gaussians capped (Sec. 7.4).

Grid4D [15] uses the same deformation field as DAMN-GS but queries it for every Gaussian. With its official configuration, it has fewer Gaussians than ours on D-NeRF and trains in 57 min on average, against our 63. Densified to our number of Gaussians as in Table 13, it takes 101 min: with the same field and as many Gaussians, DAMN-GS trains $1.6\times$ faster.

# 11. Ablation Details

This section gives the details and per-scene results of the ablations of Sec. 4.6.

## 11.1. Quad warp

The Quad warp lets every parent change its shape over time: its four corners follow cubic trajectories relative to the rigid motion of the parent, and the bilinear map of Eq. (5) carries the children with them. The three experiments of Sec. 4.6 ask whether trained models rely on the warp, whether it improves the result when the rest of the model may compensate, and whether the field could provide the corner motion instead. Trained models route a large part of the motion through the warp; it still improves the result by 0.47 dB on average when the model is retrained without it; and taking the corner motion from the field is both worse and more expensive. The warp itself is cheap: it needs no field query, and its 48 coefficients per parent take about 2.3 MiB on D-NeRF, 2% of a model. Table 16 gives the per-scene results of the first two experiments.

Table 16. **Quad warp, per scene.** PSNR change on D-NeRF when the time-varying corner terms of a trained model are frozen at evaluation, and when the model is retrained without the warp from the same first-stage checkpoint. Negative values favor the full model.

| Scene | Frozen (dB) | Retrained (dB) |
|---|---|---|
| Bouncing Balls | −6.97 | −0.94 |
| Hell Warrior | −3.31 | −0.12 |
| Hook | −8.76 | −0.05 |
| Jumping Jacks | −3.16 | −0.11 |
| Mutant | −4.76 | −0.66 |
| Stand Up | −6.87 | −0.19 |
| T-Rex | −6.00 | −1.20 |
| **Mean** | **−5.69** | **−0.47** |

**Trained models rely on the warp.** We set the coefficients of $t$, $t^2$ and $t^3$ to zero at evaluation and keep the constant term, the global parent motion and all child parameters unchanged, which freezes every Quad at its rest shape. PSNR drops on every scene, by 3.16 to 8.76 dB and by 5.69 dB on average. The corner motion is therefore not a small correction to the parent motion: the optimization routes a large part of the deformation through it, most on *Hook* and *Bouncing Balls*. Because the rest of the model was trained together with the warp, this drop measures how much a trained model relies on it, not the best quality reachable without it. The next experiment measures that.

**The warp improves the retrained result.** We retrain without corner deformation from the same first-stage checkpoint, so that the parent motion and the children can adapt to the missing warp. The full model is still better by 0.47 dB on average and by up to 1.20 dB (*T-Rex*). The warp needs no additional field query, since the corner displacements are evaluated per parent from stored coefficients. The corners are also the handles of motion editing: an edit moves them, so the Quads around a joint stretch and bend with it and the moved part stays attached to the body (Sec. 7.1).

**Learned corners are better than field-predicted ones.** Instead of learning the corner trajectories, we query the field at the four canonical corners of every parent and interpolate the residual between the field-deformed and the rigidly moved corners. On Neu3D, this is worse than the learned corners on every scene, by 0.77 dB on average (Table 18, last column).

Table 17. **Rigid, affine and bilinear Quads** on D-NeRF (PSNR). All variants are trained from the same first-stage checkpoints with the same parent and child caps. Rigid: the model retrained without warp; bilinear: Table 1.

| Scene | Rigid | Affine | Bilinear |
| --- | --- | --- | --- |
| Bouncing Balls | 40.42 | 41.52 | 41.36 |
| Hell Warrior | 42.65 | 42.68 | 42.77 |
| Hook | 40.22 | 40.28 | 40.27 |
| Jumping Jacks | 40.39 | 40.51 | 40.50 |
| Mutant | 44.05 | 44.67 | 44.71 |
| Stand Up | 47.18 | 47.35 | 47.37 |
| T-Rex | 38.98 | 40.06 | 40.18 |
| **Mean** | 41.98 | 42.44 | 42.45 |

**Bilinear against affine Quads.** To isolate the contribution of bilinear deformation, we compare the full Quad warp, $\boldsymbol{\delta}_p = \mathbf{b}_0 + \mathbf{b}_1 \bar{u} + \mathbf{b}_2 \bar{v} + \mathbf{b}_3 \bar{u}\bar{v}$ (Eq. (5)), with an affine-only variant obtained by setting $\mathbf{b}_3 = 0$. An affine Quad can translate, rotate, stretch, shear and tilt, but remains a planar parallelogram. With $\mathbf{b}_3 = \frac{1}{4} \sum_k \sigma_k \tau_k \boldsymbol{\Delta}_{p,k}$ (Sec. 3.2), the projection

$$\boldsymbol{\Delta}_{p,k}^{\text{aff}} = \boldsymbol{\Delta}_{p,k} - \sigma_k \tau_k \, \mathbf{b}_3$$

removes the bilinear term while preserving $\mathbf{b}_0$, $\mathbf{b}_1$ and $\mathbf{b}_2$. We apply it coefficientwise to the polynomial corner trajectories and train affine-only Quads from the same first-stage checkpoints, with the same parent and child caps as the full model, projecting the corner coefficients after each optimizer step so that $\mathbf{b}_3(t) = 0$. Together with the retrained model without warp, this gives rigid, affine and bilinear variants under the same budget (Table 17). Rigid parents alone are already on par with Grid4D ($41.96$ dB, Table 1) at $13.5\times$ fewer field queries. Affine deformation accounts for nearly all of the D-NeRF reconstruction gain; the bilinear term improves reconstruction on Neu3D (below) and reduces the measured adjacency distortion during editing (Sec. 7.3).

**Quad warp on Neu3D.** Table 18 repeats the warp experiments on the six Neu3D scenes, against our models of Table 11. Freezing the corner trajectories at evaluation lowers PSNR on every scene, by $0.64$ dB on average. As on D-NeRF, the models retrained without the warp do not fully compensate: they are lower by $0.17$ dB on average, less than on D-NeRF ($0.47$ dB), and by up to $0.45$ dB on *Cut Beef*. Field-predicted corners (last column) are worse than the stored trajectories on every scene, by $0.77$ dB on average and $1.74$ dB on *Flame Steak*, while they need five field queries per parent instead of one. Since the field provides the rigid motion at full temporal resolution, the cubic corner trajectories only describe how the shape of a Quad changes; on the 300-frame Neu3D sequences, they still raise the mean PSNR.

Table 18. **Quad warp on Neu3D.** PSNR change against our models of Table 11 (camera 00, same scoring). Frozen: corner terms in $t$ set to zero at evaluation. Without warp: retrained with rigid parents. Field corners: corner motion queried from the field.

| Scene | Frozen | Without warp | Field corners |
| --- | --- | --- | --- |
| Coffee Martini | $-0.67$ | $-0.09$ | $-0.51$ |
| Cook Spinach | $-0.68$ | $-0.02$ | $-0.51$ |
| Cut Beef | $-0.81$ | $-0.45$ | $-0.68$ |
| Flame Salmon | $-0.14$ | $-0.36$ | $-0.26$ |
| Flame Steak | $-0.78$ | $-0.11$ | $-1.74$ |
| Sear Steak | $-0.78$ | $+0.01$ | $-0.93$ |
| **Mean** | $\mathbf{-0.64}$ | $\mathbf{-0.17}$ | $\mathbf{-0.77}$ |

**Bilinear against affine Quads on Neu3D.** We retrain every Neu3D scene from its final configuration with the corner trajectories projected onto affine deformations after every optimization step, as on D-NeRF. Affine Quads are lower than bilinear ones by $0.20$ dB on average, and by up to $0.56$ dB on *Flame Steak* and $0.36$ dB on *Cut Beef* (Table 19). Bilinear Quads are better on five of the six scenes; the only exception is *Sear Steak* ($+0.02$ dB). The affine part alone thus stays at the level of rigid parents ($-0.17$ dB, above), and on these real scenes the gain of the warp comes from its bilinear term, whereas the synthetic D-NeRF objects need mostly affine deformation.

## 11.2. Explicit trajectories

**Cost.** With the field, a frame needs $P$ field queries, against $N$ for per-Gaussian methods; corner evaluation costs $O(P)$ and child transport $O(N)$ closed-form operations before rasterization. With the splines, at most four basis functions are nonzero at any $t$, so the global motion costs $O(PD)$ operations. The trajectories take $DMP$ coefficients and the corner controls $48P$, plus one shared knot vector. The corner coefficients are kept in both cases and are not part of this comparison. All tables fit the $13$ field outputs of Eq. (2). Rendering needs only $7$ of them: the half-extent changes are unused after the first stage (Sec. 3.2), and the rotation and translation of the center enter only through its position $\boldsymbol{\mu}'_p(t)$. Refitting the same models with the position and the frame rotation $\delta\mathbf{q}_p$ alone changes the PSNR by at most $0.01$ dB at every budget from $M{=}32$ on, at $7/13$ of the storage: $10.8$ MiB at $M{=}32$, $4.7\times$ less than the field. Like methods that store a trajectory for every Gaussian [7, 9, 10], the spline model renders without a network, but it stores one trajectory per parent: $12.6$k on D-NeRF, against $297$k Gaussians. The $2.5\times$ reduction concerns the motion representation that the splines replace; with the Gaussians, the whole

Table 19. **Bilinear against affine Quads on Neu3D.** Every scene retrained from its final configuration with the corner trajectories projected onto affine deformations; bilinear: our models of Table 11.

| Scene | Bilinear | Affine | $\Delta$PSNR |
| --- | --- | --- | --- |
| Coffee Martini | 27.78 | 27.61 | $-0.17$ |
| Cook Spinach | 32.74 | 32.68 | $-0.06$ |
| Cut Beef | 33.08 | 32.72 | $-0.36$ |
| Flame Salmon | 28.92 | 28.86 | $-0.06$ |
| Flame Steak | 33.49 | 32.93 | $-0.56$ |
| Sear Steak | 33.68 | 33.70 | $+0.02$ |
| Mean | 31.62 | 31.41 | $-0.20$ |

model shrinks from 119.4 to 89.0 MiB at $M{=}32$ (Table 21), and to 79.7 MiB with the 7 channels.

**Quality and storage.** Table 20 compares rendering with the field and with the fitted trajectories on the same trained models and with the same evaluation, so it isolates the effect of the fit; $M{=}32$ is the common budget of Tables 3 and 13, and Table 21 gives the per-scene model sizes with the field and with the splines. The sweep over $M$ (Table 22) shows how many control points the motion of each scene needs. On every scene, the loss falls steadily with $M$ until the fit reaches the field, and from there on it stays within $\pm 0.03$ dB of it. This plateau begins at $M^*$: 16 control points on *Hook*, 32 or 48 on most scenes and 80 on *Jumping Jacks*, the scene with the fastest motion, where going from 32 to 80 control points reduces the loss from 1.31 to 0.02 dB; the loss at $M{=}32$ thus comes from temporal resolution and not from a failure of the fit. Since larger budgets add nothing to the quality, $M^*$ sets only the storage a scene needs: with it, every scene stays within 0.1 dB of the field, at 20% to 86% of its storage and 27.6 MiB, about half of it, on average.

Table 20. **Explicit trajectories, per scene.** PSNR change and trajectory storage when the deformation field (50.5 MiB) is replaced by per-parent splines with $M$ control points, on the same trained model. $M^*$: start of the plateau in Table 22, the smallest tested $M$ for which it and all larger budgets are within 0.1 dB of the field.

| | $M{=}32$ | | $M{=}M^*$ | | |
| --- | --- | --- | --- | --- | --- |
| **Scene** | $\Delta$PSNR | MiB | $M^*$ | $\Delta$PSNR | MiB |
| Bouncing Balls | $-0.28$ | 14.7 | 48 | $+0.02$ | 22.0 |
| Hell Warrior | $-0.11$ | 29.1 | 48 | 0.00 | 43.6 |
| Hook | $-0.01$ | 20.2 | 16 | $-0.02$ | 10.1 |
| Jumping Jacks | $-1.31$ | 14.3 | 80 | $-0.02$ | 35.7 |
| Mutant | $+0.01$ | 23.2 | 32 | $+0.01$ | 23.2 |
| Stand Up | $-0.50$ | 19.1 | 48 | $+0.01$ | 28.6 |
| T-Rex | $-0.29$ | 19.9 | 48 | $-0.03$ | 29.9 |
| **Mean** | $-0.36$ | 20.1 | – | 0.00 | 27.6 |

**Why the fit is not fine-tuned.** We also tried fine-tuning the spline coefficients on the training images. In the configurations we tested, this increased the training PSNR but reduced the test PSNR, possibly because independent per-parent trajectories fit the 100 to 200 training time steps at the expense of the interpolation between them, which the shared hash-grid features of the field regularize. We therefore use the least-squares fit for all reported results.

## 11.3. Children and field

This section details the three variants of Table 4. Table 23 gives the billboards-only model per scene, and Table 24 the two other variants. All of them query the field once per parent.

**Billboards only.** The parents are trained alone: the first stage continues to the last iterations and no children are created. The model is then a dynamic textured-billboard representation in the sense of BBSplat [12]. It keeps the parent cap of each scene and the deformation field. The schedules of the first stage are stretched over the whole run, so that the billboards receive the same training budget as the full model. The billboards are rendered with their RGB and opacity textures. The children help most on scenes with fine texture and thin structures (Table 23), such as *T-Rex* ($+6.90$ dB), *Mutant* ($+5.12$ dB) and *Hook* ($+4.26$ dB), where planar textures cannot resolve the detail that the children recover. The exception is *Bouncing Balls*, whose smooth, uniformly colored spheres are already well represented by textured billboards (0.87 dB above the full model).

**2D children.** Each child is a 2D Gaussian surfel [1] with two scale parameters instead of three, rendered with the surfel rasterizer of 2DGS. No regularizers are added: the depth-distortion and normal-consistency losses of 2DGS are not used in the second stage, as in the full model, so the two variants differ only in the primitive. Both start from the same first-stage checkpoint of each scene and use the same number of children per parent, the same densification and pruning.

**Deformation field.** The MLP variant uses the deformation network of Deformable 3DGS [16] in its D-NeRF configuration: eight layers of width 256 with ReLU and a skip connection at the fourth layer, positional encoding with 10 frequencies for the position and 6 for the time, and the small network that maps the encoded time to a 30-dimensional feature (0.52 M parameters). It is queried at the parent centers, where the Grid4D field is queried, and outputs a translation, a rotation and a scale offset per parent; the scale offset has two components, one per axis of the parent rectangle. The rotation offset is added to the identity quaternion

Table 21. **Storage with explicit trajectories** (D-NeRF, MiB). Left: our models with the children capped at Grid4D's number of Gaussians; right: our models of Table 1 and Grid4D at the same number. Field: with the deformation field (50.5 MiB). $M{=}32$ and $M^*$: with the field replaced by splines (Table 20); both halves have the same 12.6k parents, so the trajectories take the same storage.

| | **At Grid4D's number of Gaussians** | | | **At our number of Gaussians** | | | |
|---|---|---|---|---|---|---|---|
| **Scene** | Grid4D | Ours, field | Ours, $M{=}32$ | Grid4D | Ours, field | Ours, $M{=}32$ | Ours, $M^*$ |
| Bouncing Balls | 95.0 | 94.0 (−0.96) | 58.2 (−1.29) | 95.0 | 94.0 (−0.88) | 58.2 (−1.16) | 65.5 (−0.86) |
| Hell Warrior | 66.9 | 67.2 (−0.08) | 45.8 (−0.09) | 124.4 | 121.7 (+0.41) | 100.3 (+0.30) | 114.8 (+0.41) |
| Hook | 101.6 | 101.5 (+1.25) | 71.2 (+1.24) | 128.7 | 126.7 (+1.46) | 96.4 (+1.45) | 86.3 (+1.44) |
| Jumping Jacks | 82.2 | 75.4 (+1.12) | 39.2 (−0.39) | 98.3 | 99.4 (+1.93) | 63.2 (+0.62) | 84.6 (+1.91) |
| Mutant | 102.6 | 96.3 (+0.46) | 69.0 (+0.45) | 132.6 | 129.9 (+0.74) | 102.6 (+0.75) | 102.6 (+0.75) |
| Stand Up | 76.6 | 74.7 (+0.30) | 43.3 (−0.15) | 127.9 | 125.2 (+0.95) | 93.8 (+0.45) | 103.3 (+0.96) |
| T-Rex | 110.7 | 110.1 (+0.07) | 79.5 (−0.23) | 135.9 | 139.1 (+0.08) | 108.5 (−0.21) | 118.5 (+0.05) |
| **Mean** | 90.8 | 88.4 (+0.31) | 58.0 (−0.07) | 120.4 | 119.4 (+0.67) | 89.0 (+0.31) | 96.5 (+0.67) |

Table 22. **Control-point sweep**, $\Delta$PSNR against the field. Bold: $M^*$ (Table 20).

| Scene | 4 | 8 | 16 | 32 | 48 | 64 | 80 |
|---|---|---|---|---|---|---|---|
| Bouncing Balls | −15.45 | −10.21 | −3.55 | −0.28 | **+0.02** | 0.00 | +0.01 |
| Hell Warrior | −11.03 | −5.71 | −1.13 | −0.11 | **0.00** | 0.00 | 0.00 |
| Hook | −9.26 | −1.54 | **−0.02** | −0.01 | 0.00 | −0.01 | 0.00 |
| Jumping Jacks | −18.74 | −11.25 | −3.59 | −1.31 | −0.35 | −0.14 | **−0.02** |
| Mutant | −3.63 | −1.89 | −1.11 | **+0.01** | 0.00 | 0.00 | −0.01 |
| Stand Up | −12.99 | −3.63 | −1.95 | −0.50 | **+0.01** | +0.01 | +0.02 |
| T-Rex | −18.59 | −15.87 | −5.89 | −0.29 | **−0.03** | −0.01 | +0.01 |

and composed with the parent rotation (Eq. (2)), which to first order equals the additive update of Deformable 3DGS and starts at the identity, like the output head of the Grid4D field. The MLP uses the learning rate of Deformable 3DGS, $1.6{\times}10^{-4}$ scaled by 5, decayed exponentially to $1.6{\times}10^{-6}$ over the same iterations as our field; the feature smoothness term of Grid4D has no counterpart and is dropped. Since the first stage trains the field together with the parents, the MLP variant trains both stages from scratch. All other settings are those of the full model.

**Results.** 3D children give a higher PSNR and SSIM and a lower LPIPS than 2D children on average, most on *Bouncing Balls*, *Mutant* and *T-Rex*, whose curved and thin parts are seen edge-on at the silhouettes, where a flat surfel loses its footprint. The Grid4D field gives a higher PSNR than the MLP on every scene, by 1.38 dB on average. The gap is smallest on *Mutant* (0.90 dB) and largest on *T-Rex* (2.34 dB), whose many thin bones move independently, followed by *Bouncing Balls* and *Jumping Jacks* (1.69 and 1.42 dB): the local hash-grid features of Grid4D let neighboring parts move differently, whereas a single MLP of position and time is smooth. With this MLP field, DAMN-GS still reaches 41.07 dB on average, 0.89 dB above Deformable 3DGS itself (Table 1), which queries the same network once per Gaussian, and is ahead on five of the seven scenes. The benefit of Quads therefore does not depend on the hash-grid field.

Table 23. **Billboards only, per scene** (D-NeRF, $800 \times 800$, black background). The parents trained alone, without children, against the full model of Table 1. Bold: better of the two. Table 4 gives the mean differences, computed from the unrounded scores.

| | **Bouncing Balls** | | | **Hell Warrior** | | | **Hook** | | | **Jumping Jacks** | | |
|---|---|---|---|---|---|---|---|---|---|---|---|---|
| **Variant** | PSNR↑ | SSIM↑ | LPIPS↓ | PSNR↑ | SSIM↑ | LPIPS↓ | PSNR↑ | SSIM↑ | LPIPS↓ | PSNR↑ | SSIM↑ | LPIPS↓ |
| Billboards only | **42.23** | **0.995** | 0.010 | 40.52 | 0.986 | 0.026 | 36.01 | 0.984 | 0.021 | 37.65 | 0.990 | 0.012 |
| **DAMN-GS (full)** | 41.36 | **0.995** | **0.008** | **42.77** | **0.991** | **0.015** | **40.27** | **0.992** | **0.007** | **40.50** | **0.994** | **0.006** |
| | **Mutant** | | | **Stand Up** | | | **T-Rex** | | | **Mean (7 scenes)** | | |
| **Variant** | PSNR↑ | SSIM↑ | LPIPS↓ | PSNR↑ | SSIM↑ | LPIPS↓ | PSNR↑ | SSIM↑ | LPIPS↓ | PSNR↑ | SSIM↑ | LPIPS↓ |
| Billboards only | 39.59 | 0.992 | 0.009 | 43.31 | 0.995 | 0.006 | 33.28 | 0.988 | 0.015 | 38.94 | 0.990 | 0.014 |
| **DAMN-GS (full)** | **44.71** | **0.997** | **0.003** | **47.37** | **0.997** | **0.003** | **40.18** | **0.995** | **0.008** | **42.45** | **0.994** | **0.007** |

Table 24. **Children and field, per scene** (D-NeRF, $800 \times 800$, black background). First row: the full model of Table 1. Other rows: difference of each variant from the full model in the same cell; negative PSNR and SSIM and positive LPIPS favor the full model. The mean differences give Table 4.

| | **Bouncing Balls** | | | **Hell Warrior** | | | **Hook** | | | **Jumping Jacks** | | |
|---|---|---|---|---|---|---|---|---|---|---|---|---|
| **Variant** | PSNR↑ | SSIM↑ | LPIPS↓ | PSNR↑ | SSIM↑ | LPIPS↓ | PSNR↑ | SSIM↑ | LPIPS↓ | PSNR↑ | SSIM↑ | LPIPS↓ |
| **DAMN-GS (full)** | 41.36 | 0.995 | 0.008 | 42.77 | 0.991 | 0.015 | 40.27 | 0.992 | 0.007 | 40.50 | 0.994 | 0.006 |
| 2D Gaussian children | −1.10 | −0.0009 | +0.0050 | −0.06 | −0.0004 | +0.0002 | −0.22 | −0.0006 | +0.0009 | −0.24 | −0.0005 | +0.0005 |
| Deformable 3DGS MLP field | −1.69 | −0.0006 | +0.0010 | −1.06 | −0.0027 | +0.0065 | −1.07 | −0.0017 | +0.0029 | −1.42 | −0.0016 | +0.0026 |
| | **Mutant** | | | **Stand Up** | | | **T-Rex** | | | **Mean (7 scenes)** | | |
| **Variant** | PSNR↑ | SSIM↑ | LPIPS↓ | PSNR↑ | SSIM↑ | LPIPS↓ | PSNR↑ | SSIM↑ | LPIPS↓ | PSNR↑ | SSIM↑ | LPIPS↓ |
| **DAMN-GS (full)** | 44.71 | 0.997 | 0.003 | 47.37 | 0.997 | 0.003 | 40.18 | 0.995 | 0.008 | 42.45 | 0.994 | 0.007 |
| 2D Gaussian children | −0.56 | −0.0007 | +0.0006 | +0.06 | −0.0003 | +0.0001 | −0.38 | −0.0004 | +0.0002 | −0.36 | −0.0005 | +0.0011 |
| Deformable 3DGS MLP field | −0.90 | −0.0007 | +0.0005 | −1.21 | −0.0012 | +0.0016 | −2.34 | −0.0016 | +0.0010 | −1.38 | −0.0014 | +0.0023 |


\end{document}